\documentclass[10pt]{FudanCVL}

\usepackage{xspace}
\usepackage{array,colortbl}
\usepackage{enumitem}
\usepackage{algorithm}
\usepackage[noend]{algpseudocode}
\usepackage{pifont}
\usepackage{xurl}
\crefname{figure}{Figure}{Figures}
\Crefname{figure}{Figure}{Figures}
\crefname{table}{Table}{Tables}
\Crefname{table}{Table}{Tables}

\newcommand{\cmark}{\ding{51}\xspace}

\newcommand{\xmarkg}{\textcolor{lightgray}{\ding{55}}\xspace}
\newcommand{\myparagraph}[1]{\par\noindent\textbf{#1}\space}
\newcommand{\eg}{\emph{e.g.}\xspace}

\DeclareRobustCommand{\corrauthormark}{\text{\tikz[x=1em,y=1em,baseline=0pt,line width=.045em,line join=round]{\draw (0,0) rectangle (1.02,.71);
\draw (0,.71) -- (.51,.22) -- (1.02,.71);
\draw (0,0) -- (.38,.36) (1.02,0) -- (.64,.36);}}}

\title{{\fontsize{19pt}{22.5pt}\selectfont Inverse Forcing for World Action Modeling}}

\author[1]{Lihong Lin}
\author[1]{Kaining Ying}
\author[2]{Guanglu Wan}
\author[2]{Jie Hu}
\author[1,\corrauthormark]{Henghui Ding}
\affiliation[1]{Fudan University}
\affiliation[2]{Meituan}
\contribution[\corrauthormark]{Corresponding author}
\metadata[Homepage]{\url{https://fudancvl.github.io/robotics/inverse-forcing/}}
\metadata[Code]{\url{https://github.com/FudanCVL/Inverse-Forcing}}
\metadata[Hugging Face]{\url{https://huggingface.co/FudanCVL/Inverse-Forcing}}
\metadata[Email]{\email{hujie39@meituan.com}, \email{henghui.ding@gmail.com}}

\abstract{World Action Models (WAMs) unify visual prediction and robotic control by jointly modeling future observations and actions.
However, accurate forward prediction can rely on statistical patterns in demonstrations that are sufficient to reproduce familiar trajectories without capturing the physical processes underlying the observed changes.
We introduce \textbf{Inverse Forcing (IF)}, a simple and broadly applicable training principle that promotes representations grounded in real-world dynamics.
IF trains a WAM to denoise its current observation using its own predicted future observations and actions as context.
Learning to predict the future and reconstruct the present from the same trajectories encourages the model to capture physical regularities that explain both the evolution of an interaction and the conditions from which it originated.
IF integrates seamlessly into diverse WAM architectures and enriches supervision from existing trajectories, with minimal training overhead and no inference-time overhead.
Across five WAMs (OpenWAM-$\alpha$, Motus, VPP2, Fast-WAM, and LingBot-VA) spanning diverse architectures and observation-action formulations, IF consistently improves generalization and task performance in simulation and real-world manipulation through post-training alone.
Across our main out-of-distribution evaluations, IF achieves substantial gains in success rates over the corresponding baselines with only a modest increase in training FLOPs.
}
\hypersetup{pdftitle={Inverse Forcing for World Action Modeling},pdfauthor={Lihong Lin, Kaining Ying, Guanglu Wan, Jie Hu, Henghui Ding}}

\begin{document}
\maketitle
\setstretch{1.05}
\begin{figure}[ht]
\centering
\includegraphics[width=0.97\linewidth]{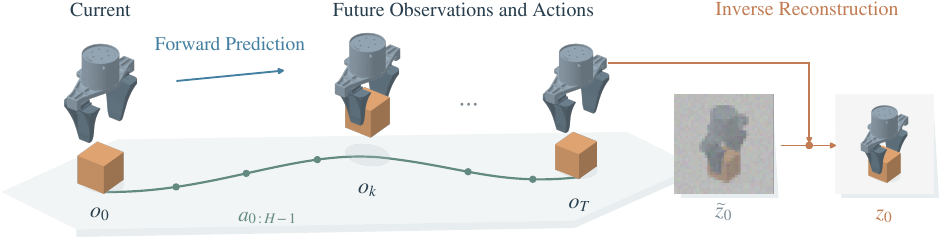}
\caption{\textbf{We Propose Inverse Forcing to Learn from Both Directions.}
Standard WAMs predict future observations and actions from the current observation.
Inverse Forcing additionally denoises the current observation, conditioned on future observations and actions.}
\label{fig:teaser}
\end{figure}

\section{Introduction}
\label{sec:intro}
World Action Models (WAMs) unify visual prediction and robotic control by jointly modeling future observations and actions~\cite{shen2025videovlavideogeneratorsgeneralizable, ye2026worldactionmodelszeroshot, zhu2025uwm, kim2026cosmospolicy}.
By connecting robot behavior with its anticipated consequences, this formulation makes the evolution of the environment a source of supervision for policy learning~\cite{tian2025seer, hu2025vpp, zhang2025dreamvla, sun2026vlajepa}. WAMs have emerged as a promising direction for learning generalizable robotic manipulation.
Recent work has developed increasingly diverse architectures and observation-action factorizations~\cite{wang2026openwamopenmodularexploration, bi2026motus2selfevolvinggeneralworld, guo2026videopredictionpolicy2, gigaworldteam2026gigaworldpolicy05fasterstrongerwam}, including approaches that use world modeling primarily to learn representations for control~\cite{yuan2026fastwamworldactionmodels, lin2026jepawam}.

However, accurately modeling demonstrated trajectories does not establish that the learned representations capture real-world dynamics~\cite{kang2025phyworld, tan2026latentworldmodels, he2026oneworld}.
On a finite training distribution, recurring associations among visual context, robot behavior, and subsequent outcomes can support prediction without capturing the physical processes underlying the observed changes~\cite{zhang2026embodiedinterpretability, sun2026afp}.
Such associations arise naturally in robot demonstrations, \eg, when particular scene configurations repeatedly accompany similar action sequences~\cite{xing2025shortcut, gerigk2026taskscrubbing}.
Reliance on these associations can limit generalization when the correlations present in the training data change at deployment~\cite{liang2026afro, kim2026dill, ding2025mosev2}.
The choice of prediction targets can shape whether a WAM relies on distribution-specific correlations or learns physical regularities that generalize beyond the training data~\cite{tan2026latentworldmodels, chen2026actioncycle}.
\emph{How can WAM training favor representations grounded in real-world dynamics?}

Training objectives should make learning general patterns grounded in real-world dynamics more advantageous than exploiting predictive associations specific to the training distribution.
We introduce \textbf{Inverse Forcing (IF)}, a simple training principle that enables the same WAM to predict future observations and actions and reconstruct the current observation from them (see \cref{fig:teaser}).
The two tasks concern the same physical process while asking the model to infer different parts of a trajectory.
Physical regularities that explain this process can support both tasks, whereas correlations sufficient for predicting familiar futures need not help reconstruct the present.
Joint training encourages the WAM to capture physical regularities shared by both tasks \cite{li2025multitaskrepresentation, zhu2025uwm}, promoting representations grounded in real-world dynamics that generalize beyond the training distribution.

We implement IF through conditional denoising: the WAM reconstructs the current observation from a strongly corrupted version using its own predicted future observations and actions as context.
We jointly optimize the original and inverse objectives over shared model parameters while preventing the inverse loss from backpropagating through the generated context. 
This formulation offers three advantages:
\textbf{(i) Seamless Integration.} IF readily integrates into diverse WAM architectures and observation-action modeling paradigms.
\textbf{(ii) Computational Efficiency.} It incurs minimal additional training cost and no inference-time overhead.
\textbf{(iii) Improved Generalization.} It improves generalization across diverse robotic tasks and environments, enhancing robustness under distribution shift.

We evaluate IF across five representative WAMs, including OpenWAM-$\alpha$~\cite{wang2026openwamopenmodularexploration}, Motus~\cite{bi2026motus}, VPP2~\cite{guo2026videopredictionpolicy2}, Fast-WAM~\cite{yuan2026fastwamworldactionmodels}, and LingBot-VA~\cite{li2026causalworldmodelingrobot}, on RoboTwin~2.0, LIBERO-Plus, RoboCasa GR-1, and real-world manipulation tasks. Each baseline comparison uses matched training and evaluation settings.
The models span distinct architectures and observation-action factorizations.
RoboTwin 2.0 tests bimanual manipulation under clean and randomized conditions, LIBERO-Plus evaluates single-arm robustness to visual perturbations, and RoboCasa GR-1 covers humanoid tabletop manipulation with dexterous hands.
All reported improvements are obtained by applying IF only during post-training of existing pretrained WAMs.
IF improves randomized RoboTwin 2.0 success by 7.8 and 5.8 percentage points for OpenWAM-$\alpha$ and Motus, respectively, after post-training on clean demonstrations.
OpenWAM-$\alpha$ and LingBot-VA improve by 14.6 and 8.8 percentage points on LIBERO-Plus, respectively, while Motus gains 8.9 points on RoboCasa GR-1.
Real-world experiments further show that IF can improve task performance beyond simulation.
Across the 12 comparisons with reported FLOPs, IF adds approximately 3\% training computation on average and no inference-time cost.
Controlled ablations support the benefits of inverse supervision and detaching generated futures.

\section{Related Work}
\label{sec:related_works}

\noindent\textbf{World Action Models.}
World Action Models link visual dynamics to robotic control by jointly modeling observations and actions within a shared generative framework.
VideoVLA, DreamZero, and Cosmos Policy repurpose pretrained video generators for action representation and visual prediction~\cite{shen2025videovlavideogeneratorsgeneralizable, ye2026worldactionmodelszeroshot, kim2026cosmospolicy}.
Cosmos Policy additionally predicts future states and values to plan action trajectories at inference~\cite{kim2026cosmospolicy}.
UWM and Motus employ modality-specific diffusion schedules to support policy learning, forward-dynamics prediction, and inverse-action inference within a unified architecture~\cite{zhu2025uwm, bi2026motus}.
Related methods either leverage predictive visual features to condition action generation~\cite{hu2025vpp, guo2026videopredictionpolicy2} or learn control-relevant representations via latent-space predictive objectives~\cite{sun2026vlajepa, lin2026jepawam}.
Fast-WAM and GigaWorld-Policy show that world-model supervision can improve policies without explicit future-video generation at inference~\cite{yuan2026fastwamworldactionmodels, gigaworldteam2026gigaworldpolicy05fasterstrongerwam}.
OpenWAM provides a systematic analysis of WAM architectural variants, information-flow designs, and pretraining configurations~\cite{wang2026openwamopenmodularexploration}.
IF complements these designs with a future-conditioned reconstruction objective during post-training.

\noindent\textbf{Dynamics Modeling for Robot Learning.}
Inverse dynamics models infer actions from current observations and anticipated visual states, enabling control conditioned on visual predictions~\cite{tian2025seer, hu2025vpp, guo2026videopredictionpolicy2}.
Recovering actions from generated transitions also supports latent-action learning through cycle consistency~\cite{chen2026actioncycle}.
Related consistency measures are used for world-model verification and self-improvement in WAV~\cite{liu2026wav} and for planning in ACID~\cite{seo2026acid}.
AFRO reconstructs current point-cloud features from future features and inferred reverse latent actions to learn 3D visual representations~\cite{liang2026afro}.
IF augments WAM post-training with denoising of the current observation conditioned on the model's own predicted future observations and actions.

\noindent\textbf{Generalization in Robot Learning.}
Spurious correlations between visual scene attributes and demonstrated actions may limit generalist robot policies' generalization under visual distribution shifts~\cite{xing2025shortcut, gerigk2026taskscrubbing}; countermeasures include visual data augmentation~\cite{xing2025shortcut}, task-conditioned attention supervision~\cite{sun2026afp}, and learning domain-invariant future representations~\cite{kim2026dill}.
Controlled evaluations further indicate that video-based predictive models can achieve accurate motion prediction within the training distribution while exhibiting poor extrapolation to previously unobserved physical regimes~\cite{kang2025phyworld}.
In addition, the selection of prediction targets influences which underlying physical variables are recoverable from the latent states of world models~\cite{tan2026latentworldmodels}.
In this context, IF augments standard training with a future-conditioned reconstruction objective to improve generalization while using the same demonstration data.

\section{Inverse Forcing}
\label{sec:method}

\begin{figure*}[htbp]
\centering
\includegraphics[width=\textwidth]{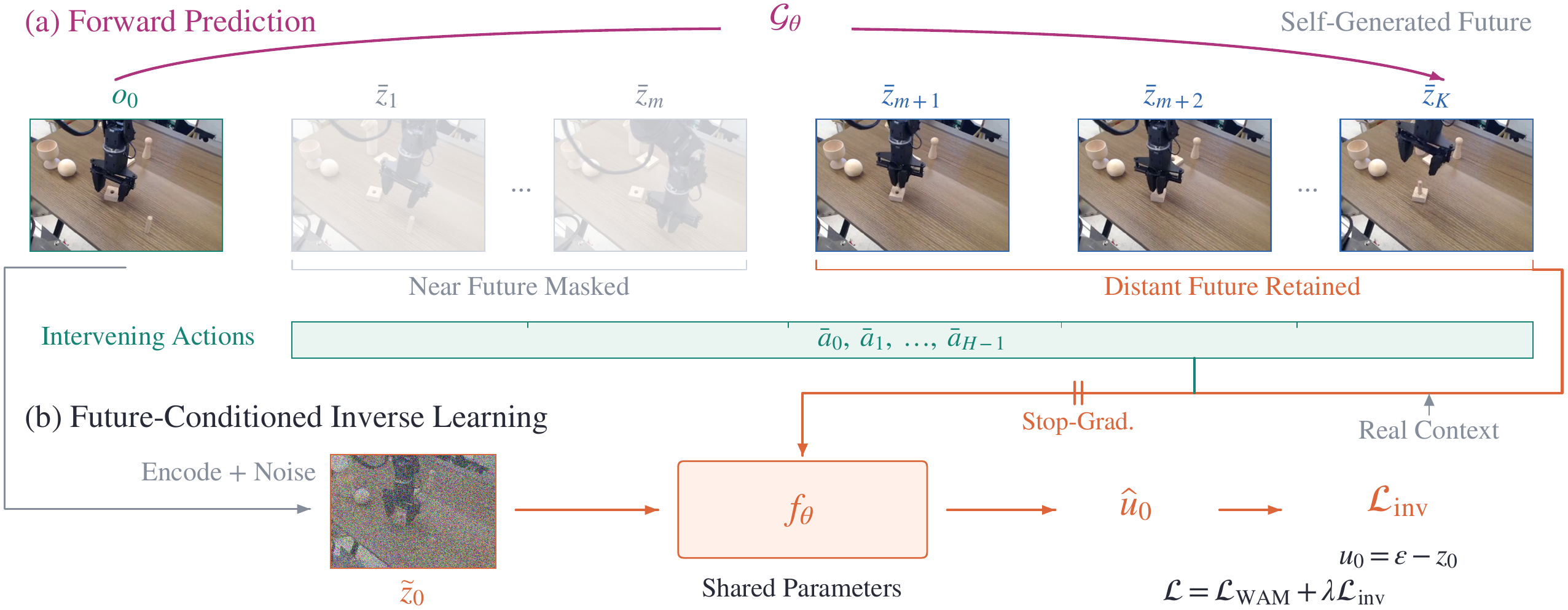}
\caption{\textbf{Inverse Forcing with Distant-Future Conditioning.}
\textbf{(a)} Real or self-generated trajectories provide future observations and actions, with near-future visual latents masked and all intervening actions retained.
\textbf{(b)} The WAM denoises $\widetilde z_0$, with velocity supervision $u_0=\epsilon-z_0$ applied only at the current visual position.
Stop-gradient blocks inverse gradients through future generation while preserving updates through the inverse pass.}
\label{fig:method}
\end{figure*}

\subsection{World Action Modeling}
\label{sec:world_action_modeling}
World Action Models (WAMs) couple visual dynamics prediction with action generation.
Given a current observation $o_0$ and conditioning information $c$, such as a language instruction, let $o_{1:T}=(o_1,\ldots,o_T)$ denote future observations and $a_{0:H-1}=(a_0,\ldots,a_{H-1})$ the action sequence.
The two sequences are indexed at their respective temporal resolutions.
World Action Modeling can be expressed through the joint conditional distribution
\begin{equation}
p_\theta\!\left(o_{1:T},a_{0:H-1}\mid o_0,c\right),
\label{eq:wam_distribution}
\end{equation}
where $\theta$ denotes model parameters.
Different architectures parameterize this distribution through joint generation or factorized observation and action prediction~\cite{zhu2025uwm, yuan2026fastwamworldactionmodels}.

Diffusion and flow-based WAMs learn these predictions through conditional denoising in visual latent and action spaces~\cite{zhu2025uwm, guo2026videopredictionpolicy2, yuan2026fastwamworldactionmodels}.
For either modality, let $x$ denote the prediction target and $h$ its conditioning inputs.
Visual targets are latent representations produced by a video encoder, while action targets are action sequences.
A target is corrupted at noise level $s\in[0,1]$ as
\begin{equation}
x_s=\alpha_s x+\sigma_s\epsilon,
\qquad \epsilon\sim\mathcal{N}(0,I),
\label{eq:forward_corruption}
\end{equation}
where $\alpha_s$ and $\sigma_s$ define the noise schedule.
The corresponding prediction network $f_\theta$ is trained with
\begin{equation}
\mathcal{L}_{\mathrm{den}}
=\mathbb{E}_{x,h,s,\epsilon}\!\left[
w(s)\left\|f_\theta(x_s,s;h)-u_s(x,\epsilon)\right\|_2^2
\right],
\label{eq:denoising_objective}
\end{equation}
where $u_s$ is the regression target and $w(s)$ weights the noise levels.
Noise prediction uses $u_s(x,\epsilon)=\epsilon$.
For linear flow matching, $\alpha_s=1-s$ and $\sigma_s=s$, with velocity target $u_s(x,\epsilon)=\epsilon-x$.
We combine visual and action losses as
\begin{equation}
\mathcal{L}_{\mathrm{WAM}}
=\lambda_o\mathcal{L}_{\mathrm{obs}}
+\lambda_a\mathcal{L}_{\mathrm{act}},
\label{eq:wam_objective}
\end{equation}
where $\lambda_o$ and $\lambda_a$ balance the two modalities.
Each term instantiates Eq.~\eqref{eq:denoising_objective} with its corresponding target, noise schedule, and conditioning inputs.
These inputs follow the model's observation-action factorization and may include the other modality's clean or noisy representations and associated noise levels.

\subsection{Future-Conditioned Inverse Learning}
\label{sec:inverse_learning}
Inverse Forcing trains a WAM to reconstruct the current observation conditioned on future observations and actions, as shown in \cref{fig:method}.
We formulate this task as conditional denoising, sharing model parameters with forward World Action Modeling.
Let $z_0$ denote the current visual latent and $z_{1:K}$ the future visual latents, where $K$ is the temporal length after visual encoding.

The future observations and actions used for inverse conditioning are obtained from recorded trajectories or generated by the WAM itself.
Let $\mathcal{G}_\theta$ denote the backbone's sampling procedure, which produces future visual latents and actions conditioned on $o_0$ and the task condition $c$, with sampling noise $\xi$.
We denote these conditioning inputs by
\begin{equation}
\overline{\mathcal{C}}=
\begin{cases}
(z_{1:K},a_{0:H-1}), & \text{real},\\[2pt]
\operatorname{sg}\!\left(\mathcal{G}_\theta(o_0,c;\xi)\right),
& \text{self-generated},
\end{cases}
\label{eq:inverse_context}
\end{equation}
where $\operatorname{sg}$ denotes stop-gradient.
For self-generated trajectories, this operation treats the sampled future as fixed evidence during each inverse update.
It blocks gradients through the sampling procedure while retaining updates to shared parameters through the inverse model call.

Using the linear flow-matching parameterization in Sec.~\ref{sec:world_action_modeling}, we corrupt the current latent as
\begin{equation}
\widetilde z_0=(1-s)z_0+s\epsilon,
\qquad \epsilon\sim\mathcal{N}(0,I).
\label{eq:inverse_corruption}
\end{equation}
The noise level $s$ is sampled uniformly from a high-noise interval $[s_{\min},s_{\max}]\subset(0,1]$, reducing the information directly available from the current input.
The inverse call receives $\widetilde z_0$, the future latents and actions $\overline{\mathcal{C}}$, and the task condition $c$.
Clean current-observation features are excluded from its conditioning inputs.
Supervision is applied only to the current visual latent:
\begin{equation}
\mathcal{L}_{\mathrm{inv}}
=\mathbb{E}\!\left[
\left\|f_\theta^{(0)}(\widetilde z_0,s;\overline{\mathcal{C}},c)
-(\epsilon-z_0)\right\|_2^2
\right],
\label{eq:inverse_objective}
\end{equation}
where $f_\theta^{(0)}$ denotes the predicted velocity at the current visual position.
The expectation is over training observations, trajectory sampling, and target corruption.

We combine the original and inverse objectives as
\begin{equation}
\mathcal{L}=\mathcal{L}_{\mathrm{WAM}}+\lambda\mathcal{L}_{\mathrm{inv}},
\label{eq:if_objective}
\end{equation}
where $\lambda$ controls the contribution of inverse supervision.
The original objective trains visual prediction and action generation, while the inverse objective uses the same parameters to reconstruct the current observation from future observations and actions.
Through this parameter sharing, inverse supervision shapes the representations used for prediction and control.

\subsection{Learning from Distant Futures}
\label{sec:distant_futures}

\noindent
\begin{minipage}[t]{0.50\linewidth}
\vspace{0pt}
Nearby future observations often retain similar robot configurations and object arrangements, providing much of the information needed to denoise the current observation.
The model can therefore reconstruct the present largely through visual matching, without necessarily learning how the scene changes over time.
We increase the temporal separation between the reconstruction target and its visual context during the inverse reconstruction process by masking near-future observations while retaining distant-future observations and the full action sequence, as shown in \cref{fig:distant_future_mask}.
\end{minipage}\hfill
\begin{minipage}[t]{0.47\linewidth}
\vspace{0pt}
\centering
\captionsetup{type=figure,hypcap=false,skip=5pt,justification=raggedright,singlelinecheck=false}
\includegraphics[width=\linewidth]{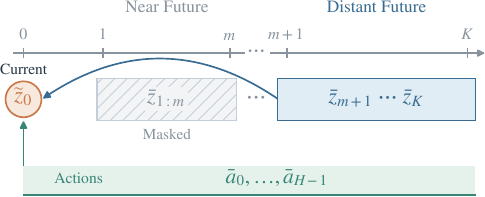}
\hyphenpenalty=10000
\captionof{figure}{\textbf{Temporal Masking for Distant-Future Conditioning.}
Near-future latents $\bar z_{1:m}$ are masked while retaining their temporal positions.
Reconstruction of the current latent uses distant latents $\bar z_{m+1:K}$ and all valid actions.}
\label{fig:distant_future_mask}
\end{minipage}
\par\medskip

Write the future latents and actions in Eq.~\eqref{eq:inverse_context} as $\overline{\mathcal{C}}=(\bar z_{1:K},\bar a_{0:H-1})$, where the bars denote quantities from either real or self-generated trajectories.
Masking the first $m$ future visual positions yields the visible conditioning inputs
\begin{equation}
\overline{\mathcal{C}}_{\mathrm{far}}
=\mathcal{M}_m(\overline{\mathcal{C}})
=\left(\bar z_{m+1:K},\bar a_{0:H-1}\right),
\label{eq:distant_context}
\end{equation}
Here, $\mathcal{M}_m$ masks the first $m$ future visual positions.
The sequence retains its original temporal layout, and $\overline{\mathcal{C}}_{\mathrm{far}}$ denotes the inputs visible to the inverse model.
Within the inverse pass, masked visual latents are zeroed and excluded as attention keys for all queries, preventing their content from being relayed through other visual or action tokens.
The complete action sequence remains available, including actions spanning the masked interval.
We use $\overline{\mathcal{C}}_{\mathrm{far}}$ as the conditioning inputs in Eq.~\eqref{eq:inverse_objective}.
For real-trajectory conditioning, we encode the retained future segment separately, excluding earlier frames from the causal encoder's input.  More details are provided in Appendix~\ref{sec:app_implementation}.

With near-future visual latents masked, the model reconstructs the current observation using distant visual latents and the intervening action sequence.
This encourages the model to learn how actions and physical state changes relate across time.
The same relationships also support forward prediction.

\subsection{Inverse Forcing across WAM Architectures}
\label{sec:if_architectures}
\begin{figure*}[htbp]
\centering
\includegraphics[width=\textwidth]{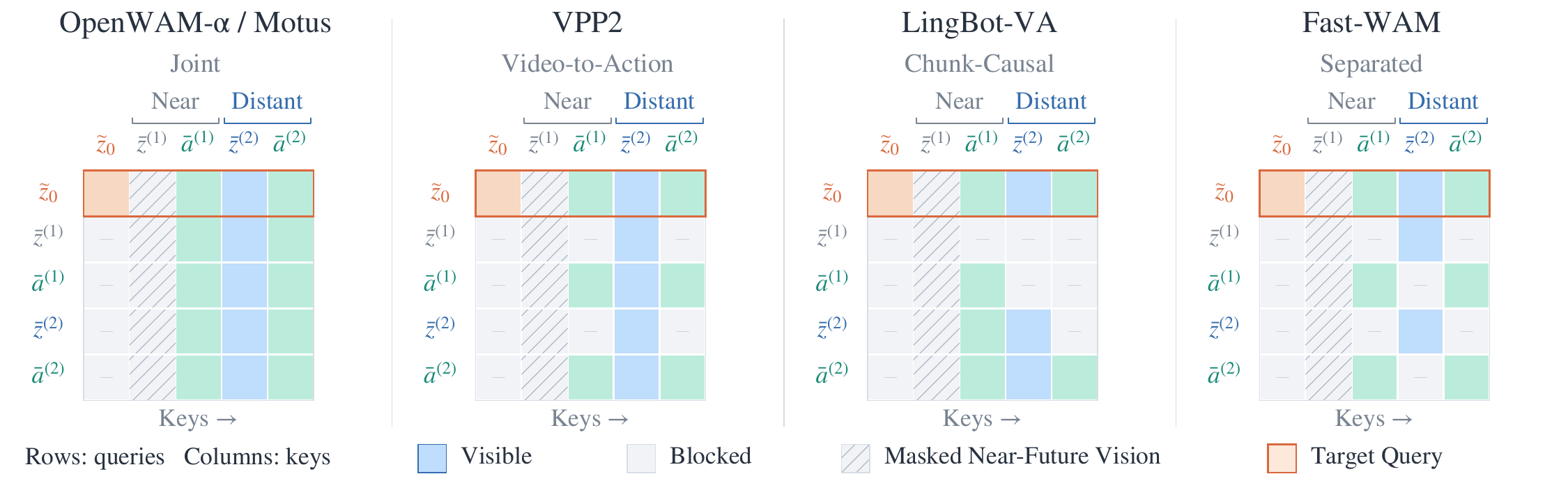}
\caption{\textbf{Inverse Forcing across WAM Architectures.}
Rows and columns denote queries and keys.
The current query (orange outline) reads visible future observations and actions, while other tokens cannot read current visual keys.
Hatching masks near-future visual latents, preserving temporal positions and all actions.}
\label{fig:architecture_adaptation}
\end{figure*}

IF adapts each WAM's information flow to inverse reconstruction while reusing its visual and action modules.
Let $M$ denote the visual-action attention mask, with rows indexing queries and columns indexing keys.
We use $0$, $v$, and $a$ to index blocks of current visual tokens, retained distant visual tokens, and valid action tokens, respectively.
The inverse pass uses the visibility pattern in \cref{fig:architecture_adaptation}:
\begin{equation}
M_{0v}=M_{0a}=\mathbf{1},
\qquad M_{v0}=M_{a0}=\mathbf{0},
\label{eq:inverse_visibility}
\end{equation}
where $\mathbf{1}$ and $\mathbf{0}$ denote fully visible and blocked submatrices.
Near-future visual keys are masked as described in Sec.~\ref{sec:distant_futures}.
The model's existing visual prediction head produces the velocity estimate used in Eq.~\eqref{eq:inverse_objective}.

Information exchange among the future visual and action tokens follows the organization of each backbone.
For OpenWAM-$\alpha$ and Motus, these tokens retain joint cross-modal visibility, $M_{va}=M_{av}=\mathbf{1}$~\cite{wang2026openwamopenmodularexploration, bi2026motus}.
For VPP2, $M_{av}=\mathbf{1}$ and $M_{va}=\mathbf{0}$ preserve information flow from future visual tokens to action tokens~\cite{guo2026videopredictionpolicy2}.
LingBot-VA retains its chunk-causal ordering, with visibility determined by the temporal order of visual and action blocks~\cite{li2026causalworldmodelingrobot}.
Fast-WAM retains separate visual and action streams among these conditioning tokens, $M_{va}=M_{av}=\mathbf{0}$~\cite{yuan2026fastwamworldactionmodels}.
Across these designs, the current reconstruction queries read both modalities under the same inverse objective.

VPP2 applies inverse supervision during video adaptation, updating the video model and an auxiliary action-conditioning branch.
The adapted video model is then frozen during action post-training (Appendix~\ref{sec:app_implementation}).
The inverse pass is used only during training, and deployment follows each model's original inference procedure.

\section{Experiments}
\label{sec:experiments}

\begin{table*}[htbp]
\centering
\begin{minipage}{0.98\textwidth}
\definecolor{wamtableaccent}{HTML}{36596F}
\definecolor{wamtablefill}{HTML}{EDF3F7}
\captionsetup{skip=4pt}
\caption{\textbf{Results on RoboTwin 2.0 under C2R Training.}
We group randomized results by primary operation. Training FLOPs are relative to each model's baseline. More details are provided in Appendix~\ref{sec:app_results}.}
\label{tab:robotwin_results}
\small
\setlength{\tabcolsep}{0pt}
\setlength{\aboverulesep}{0pt}
\setlength{\belowrulesep}{0pt}
\renewcommand{\arraystretch}{1.06}\arrayrulecolor{wamtableaccent}
\begin{tabular}{@{}>{\raggedright\arraybackslash}p{0.34\linewidth}
*{3}{>{\centering\arraybackslash}p{0.11\linewidth}
>{\columncolor{wamtablefill}[0pt][0pt]\centering\arraybackslash\leavevmode\color{wamtableaccent}}p{0.11\linewidth}}@{}}
\toprule[0.8pt]
\multirow{2}{*}{\textbf{Evaluation}}
& \multicolumn{2}{c}{\textbf{OpenWAM-$\alpha$}}
& \multicolumn{2}{c}{\textbf{Motus}}
& \multicolumn{2}{c}{\textbf{VPP2}} \\
\cmidrule(lr{4pt}){2-3}\cmidrule(lr{4pt}){4-5}\cmidrule(lr{4pt}){6-7}
\addlinespace[1.5pt]
& Baseline & \textbf{+ IF} & Baseline & \textbf{+ IF}
& Baseline & \textbf{+ IF} \\
\midrule[0.5pt]
Clean & 87.9 & 87.9 & 80.7 & \textbf{81.1} & 79.8 & \textbf{83.2} \\
\textbf{Randomized} & & & & & & \\
\hspace{4pt}Grasping and Placement & 45.6 & \textbf{54.5} & 39.6 & \textbf{45.9} & 11.9 & \textbf{14.8} \\
\hspace{4pt}Arrangement and Stacking & 58.0 & \textbf{67.0} & 53.7 & \textbf{60.7} & 8.8 & \textbf{16.8} \\
\hspace{4pt}Handover & 36.0 & \textbf{49.0} & 33.0 & \textbf{34.0} & \textbf{7.0} & 3.5 \\
\hspace{4pt}Reorientation, Shaking and Pouring & 60.0 & \textbf{66.4} & 58.6 & \textbf{63.2} & 38.0 & \textbf{45.6} \\
\hspace{4pt}Actuation & 51.2 & \textbf{53.7} & 62.8 & 62.8 & \textbf{32.5} & 30.7 \\
\hspace{4pt}Tool Use & 44.3 & \textbf{49.7} & 23.3 & \textbf{38.0} & 9.7 & \textbf{12.3} \\
\hspace{4pt}\textbf{All Tasks} & 48.8 & \textbf{56.6} & 44.7 & \textbf{50.5} & 16.3 & \textbf{19.4} \\
\midrule[0.5pt]
\textbf{Overall} & 68.3 & \textbf{72.2} & 62.7 & \textbf{65.8} & 48.0 & \textbf{51.3} \\
Relative Train FLOPs & 1.00$\times$ & 1.05$\times$ & 1.00$\times$ & 1.08$\times$ & 1.00$\times$ & 1.02$\times$ \\
\bottomrule[0.8pt]
\end{tabular}
\end{minipage}
\end{table*}

\subsection{Experimental Setup}

\noindent\textbf{Benchmarks and Data.}
We evaluate IF on three simulation benchmarks covering bimanual manipulation (RoboTwin 2.0), single-arm manipulation (LIBERO-Plus), and humanoid tabletop manipulation with dexterous hands (RoboCasa GR-1)~\cite{chen2026robotwin2, fei2026liberoplus, nvidia2025gr00tn1openfoundation}.
The evaluation includes clean in-distribution (ID) and randomized out-of-distribution (OOD) conditions in RoboTwin 2.0, as well as seven categories of OOD perturbations in LIBERO-Plus.
For post-training, we use only clean demonstrations in the RoboTwin 2.0 clean-to-random (C2R) setting, the original LIBERO dataset~\cite{liu2023libero} for LIBERO-Plus, and 100 demonstrations per task for the 24 RoboCasa GR-1 tasks.
We further evaluate three real-world manipulation tasks on the AgileX PiPER platform under both ID conditions and task-specific OOD changes in objects and their initial layouts.

\noindent\textbf{Models and Baselines.}
We evaluate OpenWAM-$\alpha$, Motus, and VPP2 on all three simulation benchmarks~\cite{wang2026openwamopenmodularexploration, bi2026motus, guo2026videopredictionpolicy2}.
LingBot-VA is evaluated on LIBERO-Plus and RoboCasa GR-1, and Fast-WAM on LIBERO-Plus~\cite{li2026causalworldmodelingrobot, yuan2026fastwamworldactionmodels}.
Each baseline uses its native training objective, while its IF counterpart adds inverse supervision.
Within each model-benchmark pair, the baseline and IF share the pretrained initialization, training data, optimizer, learning-rate schedule, batch size, number of optimizer steps, data augmentation, random seed, and evaluation protocol.
IF is applied exclusively during post-training, leaving the original pretraining and inference procedure unchanged.

\noindent\textbf{Training Details.}
We adapt each model's released training recipe to the target benchmark, using model-specific batch sizes and training budgets.
All experiments are conducted using 16 NVIDIA H100 GPUs per run.
VPP2 applies IF during video adaptation before action post-training.
For RoboTwin 2.0 C2R training, OpenWAM-$\alpha$ uses color jitter augmentation, while Motus and VPP2 do not.

\noindent\textbf{Implementation Details.}
In the stages using IF, we apply inverse supervision with probability $p=0.2$ at each optimizer step and loss weight $\lambda=1.0$.
By default, each inverse update uses one quarter of the batch.
Current visual latents are corrupted at noise levels $s\sim\mathcal{U}(0.7,1.0)$.
Self-generated context is sampled with 4 denoising steps and detached before inverse reconstruction.
VPP2 uses real futures throughout video adaptation.

\noindent\textbf{Evaluation Protocol and Metrics.}
We report task success rates using each benchmark's success criteria.
RoboTwin 2.0 evaluates 50 tasks with 100 episodes per task and evaluation condition.
LIBERO-Plus follows its official one-rollout protocol across all 10{,}030 task variants~\cite{fei2026liberoplus}.
RoboCasa GR-1 uses 50 trials per task, and real-world evaluation uses 20 trials per task and condition for each model.
Overall success is the fraction of successful episodes across all tasks in the reported setting.

Appendix~\ref{sec:app_implementation} provides more details on the trainable components and optimization settings, model-specific training budgets, IF context-mixing and masking schedules, inverse batch ratios, and evaluation protocols.

\subsection{Simulation Results}

\begin{table}[htbp]
\centering
\begin{minipage}{0.96\columnwidth}
\definecolor{wamtableaccent}{HTML}{36596F}
\definecolor{wamtablefill}{HTML}{EDF3F7}
\captionsetup{skip=4pt}
\caption{\textbf{Results on LIBERO-Plus.}
Entries report baseline / \textcolor{wamtableaccent}{\textbf{+ IF}}.
FLOPs are relative to each model's baseline.}
\label{tab:libero_plus_results}
\small
\setlength{\tabcolsep}{0pt}
\renewcommand{\arraystretch}{1.18}
\arrayrulecolor{wamtableaccent}
\newcommand{\ifresult}[2]{#1\,/\,\textcolor{wamtableaccent}{#2}}
\begin{tabular}{@{}p{0.18\linewidth}
*{5}{>{\centering\arraybackslash}p{0.164\linewidth}}@{}}
\toprule[0.8pt]
\textbf{Metric}
& \textbf{OpenWAM-$\alpha$} & \textbf{Motus} & \textbf{VPP2} & \textbf{LingBot-VA} & \textbf{Fast-WAM} \\
\midrule[0.5pt]
Camera & \ifresult{29.2}{\textbf{57.2}} & \ifresult{48.9}{\textbf{60.9}} & \ifresult{\textbf{53.5}}{52.3} & \ifresult{52.0}{\textbf{65.0}} & \ifresult{34.7}{\textbf{68.3}} \\
Robot & \ifresult{76.9}{\textbf{96.1}} & \ifresult{71.0}{\textbf{85.3}} & \ifresult{83.4}{\textbf{86.8}} & \ifresult{74.6}{\textbf{86.8}} & \ifresult{53.0}{\textbf{80.3}} \\
Language & \ifresult{\textbf{86.4}}{84.3} & \ifresult{90.7}{\textbf{94.1}} & \ifresult{86.3}{\textbf{87.7}} & \ifresult{\textbf{71.6}}{71.0} & \ifresult{71.8}{\textbf{75.8}} \\
Light & \ifresult{94.7}{\textbf{97.6}} & \ifresult{88.2}{\textbf{90.8}} & \ifresult{86.8}{\textbf{92.5}} & \ifresult{82.4}{\textbf{87.3}} & \ifresult{88.2}{\textbf{95.8}} \\
Background & \ifresult{85.9}{\textbf{96.3}} & \ifresult{70.3}{\textbf{74.3}} & \ifresult{\textbf{80.6}}{79.9} & \ifresult{70.8}{\textbf{77.7}} & \ifresult{68.9}{\textbf{75.9}} \\
Noise & \ifresult{37.3}{\textbf{66.7}} & \ifresult{45.0}{\textbf{57.3}} & \ifresult{\textbf{54.8}}{53.9} & \ifresult{54.5}{\textbf{72.1}} & \ifresult{60.5}{\textbf{87.9}} \\
Layout & \ifresult{76.0}{\textbf{85.1}} & \ifresult{79.9}{\textbf{84.3}} & \ifresult{83.0}{\textbf{84.9}} & \ifresult{75.9}{\textbf{81.4}} & \ifresult{69.2}{\textbf{81.2}} \\
\midrule[0.35pt]
\rowcolor{wamtablefill}[0pt][0pt]
\textbf{Overall} & \ifresult{67.3}{\textbf{81.9}} & \ifresult{69.6}{\textbf{77.6}} & \ifresult{74.5}{\textbf{75.8}} & \ifresult{68.0}{\textbf{76.8}} & \ifresult{62.3}{\textbf{80.4}} \\
FLOPs ($\times$) & \ifresult{1.00}{1.05} & \ifresult{1.00}{1.06} & \ifresult{1.00}{1.02} & \ifresult{1.00}{1.01} & \ifresult{1.00}{1.02} \\
\bottomrule[0.8pt]
\end{tabular}
\end{minipage}
\end{table}

\myparagraph{RoboTwin 2.0.}
\cref{tab:robotwin_results} reports C2R results under clean and randomized evaluation.
IF raises randomized success from 48.8\% to 56.6\% for OpenWAM-$\alpha$ and from 44.7\% to 50.5\% for Motus, gains of 7.8 and 5.8 percentage points, respectively, while maintaining their clean performance.
Improvements span all six task groups for OpenWAM-$\alpha$ and five for Motus.
The largest gains occur in handover for OpenWAM-$\alpha$ and tool use for Motus, reaching 13.0 and 14.7 percentage points, respectively.
Per-task results are provided in Appendix~\ref{sec:app_results}.

\myparagraph{LIBERO-Plus.}
\cref{tab:libero_plus_results} reports generalization across seven perturbation categories.
IF increases overall success from 67.3\% to 81.9\% for OpenWAM-$\alpha$, with gains of 8.0 and 1.3 percentage points for Motus and VPP2, respectively.
For OpenWAM-$\alpha$ and Motus, improvements span six and seven categories, respectively, and are largest under changes in camera viewpoint, robot initial state, and sensor noise.
Across these three categories, the two models gain 12.0-29.4 percentage points, demonstrating improved robustness to changes in visual observations and task initialization.
LingBot-VA and Fast-WAM achieve overall success rates of 76.8\% and 80.4\% with IF, respectively.

\myparagraph{RoboCasa GR-1.}
\cref{tab:robocasa_gr1_results} reports results across 24 humanoid tabletop manipulation tasks.
IF improves success for three of the four WAMs, raising the mean from 43.9\% to 46.6\%.
Motus achieves the largest gain, with success increasing from 28.6\% to 37.5\%.

\begin{figure*}[!t]
\centering
\includegraphics[width=\textwidth]{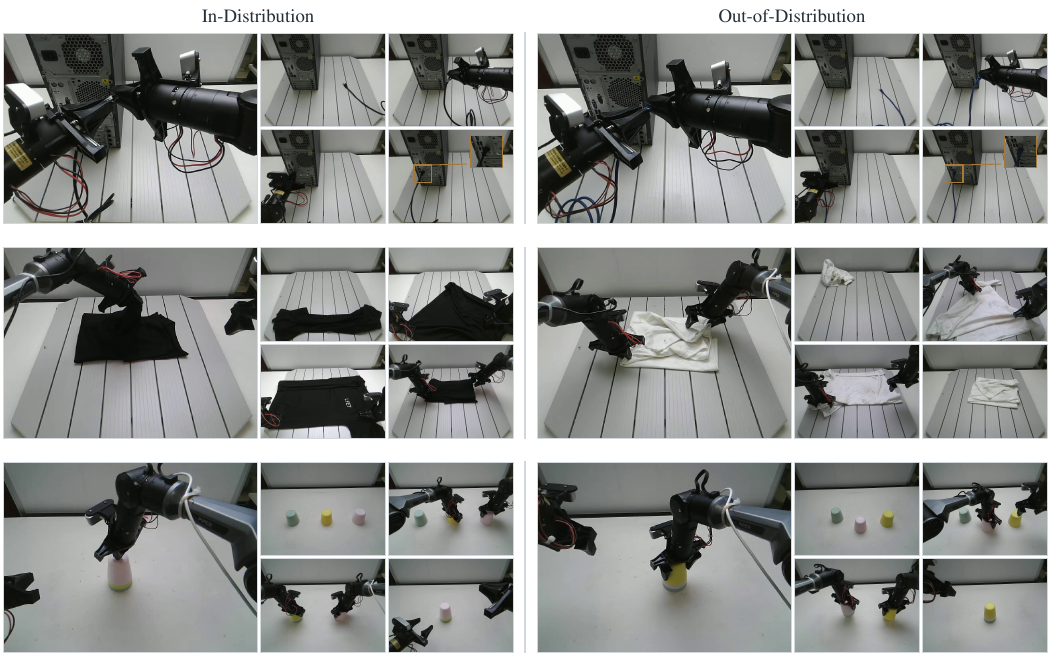}
\caption{\textbf{Real-World Experiments.}
Ethernet cable insertion, garment folding, and cup stacking (top to bottom) under in-distribution (left) and out-of-distribution (right) conditions.}
\label{fig:real_world_rollouts}
\end{figure*}

\begin{table}[htbp]
\centering
\begin{minipage}{0.64\columnwidth}
\definecolor{wamtableaccent}{HTML}{36596F}
\definecolor{wamtablefill}{HTML}{EDF3F7}
\captionsetup{skip=4pt}
\caption{\textbf{Results on RoboCasa GR-1 across 24 Tasks.}
FLOPs are relative to each model's baseline.}
\label{tab:robocasa_gr1_results}
\centering
\small
\setlength{\tabcolsep}{0pt}
\renewcommand{\arraystretch}{1.08}
\arrayrulecolor{wamtableaccent}
\begin{tabular}{@{}p{0.38\linewidth}
>{\centering\arraybackslash}p{0.31\linewidth}
>{\centering\arraybackslash}p{0.31\linewidth}@{}}
\toprule[0.8pt]
\hspace{4pt}\textbf{Method}
& \textcolor{wamtableaccent}{\textbf{Overall}} & Train FLOPs \\
\midrule[0.5pt]
\hspace{4pt}OpenWAM-$\alpha$ & \textbf{53.8} & 1.00$\times$ \\
\rowcolor{wamtablefill}[0pt][0pt]
\quad\textcolor{wamtableaccent}{\textbf{+ IF}} & \textcolor{wamtableaccent}{51.6} & \textcolor{wamtableaccent}{1.02$\times$} \\
\addlinespace[2pt]
\hspace{4pt}Motus & 28.6 & 1.00$\times$ \\
\rowcolor{wamtablefill}[0pt][0pt]
\quad\textcolor{wamtableaccent}{\textbf{+ IF}} & \textcolor{wamtableaccent}{\textbf{37.5}} & \textcolor{wamtableaccent}{1.06$\times$} \\
\addlinespace[2pt]
\hspace{4pt}VPP2 & 56.2 & 1.00$\times$ \\
\rowcolor{wamtablefill}[0pt][0pt]
\quad\textcolor{wamtableaccent}{\textbf{+ IF}} & \textcolor{wamtableaccent}{\textbf{57.2}} & \textcolor{wamtableaccent}{1.02$\times$} \\
\addlinespace[2pt]
\hspace{4pt}LingBot-VA & 36.8 & 1.00$\times$ \\
\rowcolor{wamtablefill}[0pt][0pt]
\quad\textcolor{wamtableaccent}{\textbf{+ IF}} & \textcolor{wamtableaccent}{\textbf{40.2}} & \textcolor{wamtableaccent}{1.01$\times$} \\
\bottomrule[0.8pt]
\end{tabular}
\end{minipage}
\end{table}

\myparagraph{Training Cost.}
Training FLOPs include the native objective, context generation, and inverse updates, and are normalized to the corresponding model's baseline under the same training setting.
As shown in \crefrange{tab:robotwin_results}{tab:robocasa_gr1_results}, across the 12 model-benchmark pairs, IF uses 1.01-1.08$\times$ the training computation of the corresponding baselines, with an average increase of approximately 3\%.
The added cost is limited by applying inverse supervision intermittently to a subset of the batch and generating futures with few denoising steps. More details are provided in Appendix~\ref{sec:app_compute}.
All additional computation occurs during post-training, leaving inference unchanged.

\subsection{Real-World Experiments}

We study three real-world manipulation tasks on a bimanual AgileX PiPER platform.
In Ethernet cable insertion, the robot picks up a cable from the table, transfers it between grippers, and inserts its connector into a port on the rear panel of a desktop computer.
In garment folding, the robot uses both arms to arrange and fold a shirt from varied initial configurations into a compact form.
In cup stacking, the robot uses both arms to pick up and nest cups into a single stack.
Together, these tasks span short- and long-horizon manipulation of rigid and deformable objects, with challenges in precise alignment, bimanual coordination, and multistage execution.
We post-train a separate policy for each task and compare OpenWAM-$\alpha$ with and without IF against a $\pi_{0.5}$ baseline trained on the same demonstration data~\cite{wang2026openwamopenmodularexploration, black2025pi05}.

\begin{figure}[htbp]
\centering
\captionsetup{skip=5pt}
\includegraphics[width=0.98\linewidth]{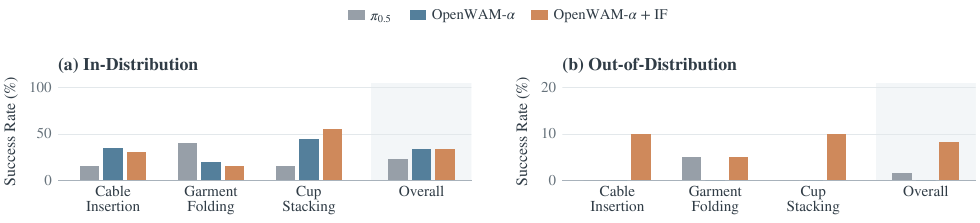}
\caption{\textbf{Real-World Results.}
Task success rates under in-distribution (ID) and out-of-distribution (OOD) conditions.}
\label{fig:real_world_results}
\end{figure}

As shown in \cref{fig:real_world_rollouts}, we evaluate performance under in-distribution (ID) and task-specific out-of-distribution (OOD) conditions, with 20 trials per task and condition for each model.
For cable insertion, ID evaluation uses a black cable consistent with the demonstrations, while OOD evaluation uses an unseen blue cable with matching physical specifications.
For garment folding, all training demonstrations use black garments, and OOD evaluation uses a previously unseen white garment.
For cup stacking, all training demonstrations and ID trials start with cups arranged in a single row, while OOD trials use randomized initial layouts.
Details of the experimental platform, data collection, training and inference settings, and evaluation protocols are provided in Appendix~\ref{sec:app_real_world}.

\cref{fig:real_world_results} reports task success under ID and OOD conditions.
Under OOD conditions, OpenWAM-$\alpha$ achieves 8.3\% average success with IF, compared with 0\% without IF and 1.7\% for $\pi_{0.5}$.
The largest gains occur in cable insertion and cup stacking, where success increases from 0\% to 10\%.

\subsection{Ablation Studies and Analysis}

\begin{table}[htbp]
\centering
\begin{minipage}{0.72\columnwidth}
\definecolor{wamtableaccent}{HTML}{36596F}
\definecolor{wamtablefill}{HTML}{EDF3F7}
\captionsetup{skip=4pt}
\caption{\textbf{Inverse-Supervision Variants on OpenWAM-$\alpha$.}
Success rates on RoboTwin.}
\label{tab:inverse_supervision_ablation}
\small
\setlength{\tabcolsep}{0pt}
\renewcommand{\arraystretch}{1.06}
\arrayrulecolor{black!65}
\begin{tabular}{@{}
>{\centering\arraybackslash}p{0.16\linewidth}
>{\centering\arraybackslash}p{0.22\linewidth}
>{\centering\arraybackslash}p{0.20\linewidth}
>{\centering\arraybackslash}p{0.16\linewidth}
>{\centering\arraybackslash}p{0.26\linewidth}@{}}
\toprule[0.7pt]
\multicolumn{2}{c}{Inverse Futures}
& \multirow{2}{*}{Stop-Grad.}
& \multirow{2}{*}{Clean $\uparrow$}
& \multirow{2}{*}{Randomized $\uparrow$} \\
\cmidrule(lr){1-2}
Real & Generated & & & \\
\midrule[0.4pt]
\xmarkg & \xmarkg
& \textcolor{black!35}{--} & 87.60 & 42.40 \\
\addlinespace[2pt]
\cmark & \xmarkg
& \textcolor{black!35}{--} & 88.60 & 48.96 \\
\cmark & \cmark & \xmarkg & 81.4 & 24.6 \\
\rowcolor{wamtablefill}[0pt][0pt]
\cmark & \cmark & \cmark
& \textcolor{wamtableaccent}{\textbf{87.32}}
& \textcolor{wamtableaccent}{\textbf{51.16}} \\
\bottomrule[0.7pt]
\end{tabular}
\end{minipage}
\end{table}

We study inverse learning with OpenWAM-$\alpha$ under RoboTwin 2.0 C2R training.
These runs omit color jitter and are evaluated under clean and randomized conditions, with 50 episodes per task and condition. More details are provided in Appendix~\ref{sec:app_ablations}.

\noindent\textbf{Future Sources and Gradient Flow.}
We compare four variants: a baseline trained only on the forward objective, inverse reconstruction conditioned on real futures, and reconstruction conditioned on mixed real and self-generated futures with or without stop-gradient through generation, as shown in \cref{tab:inverse_supervision_ablation}.
These comparisons examine the contribution of inverse supervision, the benefit of adding self-generated futures, and the effect of allowing inverse gradients to pass through future generation.
Conditioning inverse reconstruction on real futures increases randomized success from 42.40\% to 48.96\%, and mixing real and detached self-generated futures further improves it to 51.16\%, while clean success remains between 87.32\% and 88.60\%.
The gains are thus concentrated in randomized evaluation, suggesting improved generalization beyond the clean training conditions.
Allowing gradients through future generation instead reduces clean and randomized success to 81.4\% and 24.6\%.
This gradient path allows the inverse objective to modify generated futures to facilitate reconstruction without necessarily improving prediction accuracy.
Stop-gradient blocks this route while retaining updates through the inverse reconstruction pass.
The results support treating generated futures as fixed conditioning during each inverse update.

\noindent
\begin{minipage}[t]{0.56\linewidth}
\vspace{0pt}
\noindent\textbf{Near-Future Masking.}
We compare IF using all future visual observations with IF using only distant-future observations, retaining the same action sequence in both cases, as shown in \cref{tab:near_future_masking_ablation}.
Masking increases the randomized success rate from 48.08\% to 51.16\%, while the clean success rate decreases from 88.44\% to 87.32\%.
These results suggest that restricting access to visually similar nearby observations can improve generalization under distribution shift.
\end{minipage}\hfill
\begin{minipage}[t]{0.40\linewidth}
\vspace{0pt}
\centering
\definecolor{wamtableaccent}{HTML}{36596F}
\definecolor{wamtablefill}{HTML}{EDF3F7}
\captionsetup{type=table,hypcap=false,skip=4pt,justification=raggedright,singlelinecheck=false}
\captionof{table}{\textbf{Near-Future Visual Masking.}}
\label{tab:near_future_masking_ablation}
\small
\setlength{\tabcolsep}{0pt}
\renewcommand{\arraystretch}{1.06}
\arrayrulecolor{black!65}
\begin{tabular}{@{}
>{\raggedright\arraybackslash\hspace{4pt}}p{0.34\linewidth}
>{\centering\arraybackslash}p{0.33\linewidth}
>{\columncolor{wamtablefill}[0pt][0pt]\centering\arraybackslash}p{0.33\linewidth}@{}}
\toprule[0.6pt]
\multirow{2}{*}{Condition}
& \multicolumn{2}{c}{Near-Future Visuals} \\
\cmidrule(l){2-3}
& Visible & \textcolor{wamtableaccent}{Masked} \\
\specialrule{0.4pt}{0pt}{0pt}
Clean $\uparrow$
& 88.44 & \textcolor{wamtableaccent}{\textbf{87.32}} \\
Randomized $\uparrow$
& 48.08 & \textcolor{wamtableaccent}{\textbf{51.16}} \\
\bottomrule[0.6pt]
\end{tabular}
\arrayrulecolor{black}
\end{minipage}
\par\medskip

\section{Discussion}
\label{sec:discussion}

\noindent\textbf{Discussion.}
A video model trained for forward prediction learns how scenes evolve under training behaviors and environments.
Physical regularities and data-collection correlations can both support accurate predictions, but the latter may fail when deployment conditions change.
IF encourages learning physical relationships that support both predicting an interaction's continuation and reconstructing its starting point.
Training objectives, model capacity, and data scale influence whether a world model learns physical knowledge that transfers beyond its training distribution.

\noindent\textbf{Limitations.}
Our experiments apply IF only during post-training of existing WAMs.
Whether introducing inverse supervision during large-scale pretraining, or applying it throughout both stages, yields further benefits remains unexplored.
Although our evaluations cover diverse architectures, they do not establish how IF's gains scale with model capacity or the amount of pretraining data.

\section{Conclusion}
\label{sec:conclusion}

We introduce Inverse Forcing (IF), a simple and broadly applicable training principle for World Action Models.
IF jointly trains a model to predict future observations and actions and to reconstruct the current observation using its own predicted future observations and actions as context.
By requiring each trajectory to support both forward prediction and inverse reconstruction, IF encourages the model to learn physical regularities that explain the evolution of an interaction and the conditions from which it originated.
This complementary supervision enriches learning from existing trajectories without requiring changes to the underlying model architecture or inference procedure.
Extensive experiments across five representative WAM architectures, multiple simulation benchmarks, and real-world manipulation tasks demonstrate improvements in generalization and task performance.
Notably, these gains are obtained through post-training alone, with minimal additional training cost and no inference-time overhead.

\clearpage
\setstretch{1}
\beginappendix
\suppressfloats[t]
\section*{Contents}
\begin{itemize}[leftmargin=0pt,label={},itemsep=0.5em]
\item \hyperref[sec:app_implementation]{\textbf{\ref*{sec:app_implementation}. Implementation and Experimental Details.}}
IF integration across WAM architectures, training configurations, and evaluation protocols.

\item \hyperref[sec:app_results]{\textbf{\ref*{sec:app_results}. Detailed Benchmark Results.}}
Per-task results by evaluation setting and perturbation category.

\item \hyperref[sec:app_real_world]{\textbf{\ref*{sec:app_real_world}. Real-World Experiments.}}
Demonstration data, training and inference settings, and evaluation protocols.

\item \hyperref[sec:app_ablations]{\textbf{\ref*{sec:app_ablations}. Extended Ablation Studies.}}
Comparisons of inverse-supervision variants and future encoding.

\item \hyperref[sec:app_compute]{\textbf{\ref*{sec:app_compute}. Computational Cost Analysis.}}
Training FLOP accounting, cost breakdowns for future generation and inverse updates, and inference cost.
\end{itemize}

\FloatBarrier
\section{Implementation and Experimental Details}
\label{sec:app_implementation}

Real-world experiments are detailed in Appendix~\ref{sec:app_real_world}.

\subsection{Training Configurations}
\label{sec:app_training}

\cref{tab:app_training} summarizes the model-specific post-training configurations.
Each baseline and its IF counterpart share the configuration, differing only in inverse supervision.

\begin{table*}[htbp]
\centering
\begin{minipage}{0.96\textwidth}
\captionsetup{skip=4pt}
\caption{\textbf{Post-Training Configurations.}
Batch denotes the global batch size.
VPP2 uses the same two-stage schedule on all three benchmarks.}
\label{tab:app_training}
\small
\setlength{\tabcolsep}{0pt}
\renewcommand{\arraystretch}{1.12}
\arrayrulecolor{black}
\begin{tabular}{@{}p{0.14\linewidth}
p{0.17\linewidth}
p{0.25\linewidth}
>{\centering\arraybackslash}p{0.07\linewidth}
>{\centering\arraybackslash}p{0.09\linewidth}
>{\centering\arraybackslash}p{0.09\linewidth}
>{\centering\arraybackslash}p{0.19\linewidth}@{}}
\toprule
\textbf{Model} & \textbf{Benchmark} & \textbf{Trainable Components} & Batch & \shortstack{Optimizer\\Steps} & Peak LR & Schedule \\
\midrule
OpenWAM-$\alpha$
& RoboTwin C2R & Video + Action & 256 & 10{,}740 & $1\times10^{-4}$ & cosine, 5\% warmup \\
& LIBERO & Video + Action & 256 & 10{,}690 & $1\times10^{-4}$ & cosine, 5\% warmup \\
& RoboCasa GR-1 & Video + Action & 128 & 23{,}535 & $1\times10^{-4}$ & cosine, 5\% warmup \\
\midrule
Motus
& RoboTwin C2R & Video + Action + Understanding & 128 & 21{,}480 & $5\times10^{-5}$ & linear, 200 warmup \\
& LIBERO & Video + Action + Understanding & 128 & 20{,}000 & $5\times10^{-5}$ & linear, 200 warmup \\
& RoboCasa GR-1 & Video + Action + Understanding & 128 & 22{,}035 & $5\times10^{-5}$ & linear, 200 warmup \\
\midrule
VPP2 (Stage 1)
& All Three & Video + Auxiliary Action (IF) & 64 & 10{,}000 & $5\times10^{-6}$ & cosine, 200 warmup \\
VPP2 (Stage 2)
& All Three & Action + Proprio & 256 & 10{,}000 & $1\times10^{-4}$ & cosine, 500 warmup \\
\midrule
LingBot-VA
& LIBERO & Full Model & 80 & 5{,}000 & $1\times10^{-5}$ & constant, 10 warmup \\
& RoboCasa GR-1 & Full Model & 32 & 12{,}500 & $1\times10^{-5}$ & constant, 10 warmup \\
\midrule
Fast-WAM
& LIBERO & Action & 128 & 21{,}700 & $1\times10^{-4}$ & cosine \\
\bottomrule
\end{tabular}
\end{minipage}
\end{table*}

\noindent\textbf{Initialization and Data.}
For OpenWAM-$\alpha$, Motus, and VPP2, we use the OpenWAM-$\alpha$ release, the Stage-2 Motus checkpoint, and the official VPP2 LIBERO video model, respectively.
For VPP2, the baseline and IF variants initialize the Stage~2 action backbone from the same official LIBERO video checkpoint, following the released recipe.
LingBot-VA is initialized from the released \texttt{lingbot-va-base} checkpoint.
For the additional LIBERO-Plus evaluation, Fast-WAM uses its Wan2.2-TI2V-5B video backbone with the released action-expert initialization.
We train a single multitask policy for each benchmark.
RoboTwin 2.0 C2R uses 50 clean demonstrations per task.
LIBERO uses all four training suites, and RoboCasa GR-1 uses 100 of the 1{,}000 demonstrations available per task.

\noindent\textbf{Data Augmentation.}
For C2R training, color jitter is disabled for Motus and VPP2 to preserve the appearance distribution of the clean demonstrations and more closely reflect out-of-distribution deployment under unanticipated visual shifts.
OpenWAM-$\alpha$ follows its released C2R augmentation recipe~\cite{wang2026openwamopenmodularexploration}, with brightness, contrast, and saturation strengths of $0.2$ each.
Augmentation settings are identical for each baseline and its IF counterpart, and color jitter is disabled during evaluation.
Color jitter is disabled for OpenWAM-$\alpha$, Motus, and Fast-WAM on LIBERO.
OpenWAM-$\alpha$ also uses color jitter on RoboCasa GR-1.
LingBot-VA uses its released LIBERO augmentations.

\noindent\textbf{Trainable Components.}
To keep training and inference consistent, Fast-WAM updates only its action component during LIBERO post-training.
Motus keeps its vision-language backbone frozen~\cite{bi2026motus}.
Image and text encoders are frozen in OpenWAM-$\alpha$, Motus, VPP2, and Fast-WAM.

\noindent\textbf{VPP2 Two-Stage Training.}
Stage~1 adapts the official video checkpoint using its native video flow-matching objective~\cite{guo2026videopredictionpolicy2}.
With probability $0.2$, IF adds current-frame reconstruction using real futures as conditioning inputs, with loss weight $1$ and one quarter of the batch.
The auxiliary branch adopts VPP2's action-expert architecture: a linear action embedding, 40 transformer blocks (hidden size 512), and text and timestep embeddings.
Its backbone is initialized from pretrained video weights using VPP2's weight-interpolation procedure, while the action input projection is randomly initialized.
The branch is used only for Stage~1 inverse reconstruction, encoding clean demonstration actions into layerwise keys and values.
The inverse gradients update the video model and this auxiliary branch, while the action output head and proprioceptive projection remain frozen.
The video model uses a learning rate of $5\times10^{-6}$, and the auxiliary branch uses $1\times10^{-4}$.

At the end of Stage~1, we discard the auxiliary action-conditioning branch.
Stage~2 freezes the adapted video model and trains a new action expert and proprioceptive projection with the native action objective.
Both variants use the common action-backbone initialization described above, with randomly initialized action input/output projections and proprioceptive projection.
Both stages run for 10{,}000 optimizer steps on each benchmark.

\subsection{Inverse Forcing Implementation}
\label{sec:app_if_configuration}

Algorithm~\ref{alg:inverse_forcing} summarizes the IF training procedure.
At optimizer step $k$, inverse supervision is activated with probability $p$, and $\rho_k$ specifies the probability of using self-generated futures.
The ratio $r$ controls the inverse batch size relative to the training batch.

\begin{table*}[htbp]
\centering
\begin{minipage}[t]{0.48\textwidth}
\vspace{0pt}
\captionsetup{type=algorithm,name=Algorithm,labelfont=bf,skip=4pt,justification=raggedright,singlelinecheck=false}
\captionof{algorithm}{Inverse Forcing Training}
\label{alg:inverse_forcing}
\small
\hrule
\vspace{3pt}
\begin{algorithmic}[1]
\Require Pretrained WAM $f_\theta$, training data $\mathcal{D}$
\Require $p$, $r$, $\lambda$, $m$, $\{\rho_k\}$, $[s_{\min},s_{\max}]$
\For{each optimizer step $k$}
\State Sample training batch $\mathcal{B}$ from $\mathcal{D}$
\State $\mathcal{L}\gets\mathcal{L}_{\mathrm{WAM}}(\mathcal{B};\theta)$ \Comment{Eq.~\eqref{eq:wam_objective}}
\State Sample $b\sim\operatorname{Bernoulli}(p)$
\If{$b=1$}
\State Sample inverse windows from $\mathcal{B}$ at ratio $r$
\State Sample $g\sim\operatorname{Bernoulli}(\rho_k)$
\If{$g=1$}
\State $\overline{\mathcal{C}}\gets\operatorname{sg}(\mathcal{G}_\theta(o_0,c;\xi))$
\Else
\State $\overline{\mathcal{C}}\gets(z_{1:K},a_{0:H-1})$
\EndIf
\State $\overline{\mathcal{C}}_{\mathrm{far}}\gets\mathcal{M}_m(\overline{\mathcal{C}})$ \Comment{Eq.~\eqref{eq:distant_context}}
\State Sample $s\sim\mathcal{U}(s_{\min},s_{\max})$, $\epsilon\sim\mathcal{N}(0,I)$
\State $\widetilde z_0\gets(1-s)z_0+s\epsilon$
\State $\hat u_0\gets f_\theta^{(0)}(\widetilde z_0,s;\overline{\mathcal{C}}_{\mathrm{far}},c)$
\State $\mathcal{L}_{\mathrm{inv}}\gets\operatorname{MSE}(\hat u_0,\epsilon-z_0)$
\State $\mathcal{L}\gets\mathcal{L}+\lambda\mathcal{L}_{\mathrm{inv}}$
\EndIf
\State Update trainable parameters using $\nabla_\theta\mathcal{L}$
\EndFor
\end{algorithmic}
\vspace{4.9pt}
\hrule
\end{minipage}\hfill
\begin{minipage}[t]{0.48\textwidth}
\vspace{0pt}
\centering
\begin{minipage}{0.96\columnwidth}
\captionsetup{skip=4pt}
\captionof{table}{\textbf{Inverse Forcing Configuration.}}
\label{tab:app_if_configuration}
\definecolor{ifconfigaccent}{HTML}{36596F}
\definecolor{ifconfigfill}{HTML}{EDF3F7}
\small
\setlength{\tabcolsep}{0pt}
\setlength{\aboverulesep}{1.5pt}
\setlength{\belowrulesep}{1.5pt}
\renewcommand{\arraystretch}{1.16}
\arrayrulecolor{ifconfigaccent}
\begin{tabular}{@{}>{\raggedright\arraybackslash}p{0.60\linewidth}
@{\hspace{0.03\linewidth}}>{\raggedright\arraybackslash}p{0.37\linewidth}@{}}
\toprule[0.8pt]
\rowcolor{ifconfigfill}[0pt][0pt]
\multicolumn{2}{@{}l@{}}{\makebox[0.63\linewidth][l]{\textcolor{ifconfigaccent}{\textbf{Inverse Supervision}}}\textbf{Value}} \\
\midrule[0.4pt]
Update Probability $p$ & $0.2$ \\
Inverse Batch Ratio $r$ (default) & $1/4$ \\
\hspace{6pt}LingBot-VA on RoboCasa GR-1 & $1/2$ \\
\hspace{6pt}LingBot-VA on LIBERO & $1/5$ \\
Loss Weight $\lambda$ (default) & $1.0$ \\
\hspace{6pt}LingBot-VA & $0.1$ \\
Current-Latent Noise $s$ & $\mathcal{U}(0.7,1.0)$ \\
\midrule[0.4pt]
\rowcolor{ifconfigfill}[0pt][0pt]
\multicolumn{2}{@{}l@{}}{\textcolor{ifconfigaccent}{\textbf{Future Conditioning}}} \\
Generation Denoising Steps & $4$ \\
Stop-Gradient on Generated Futures & Yes \\
Masked Future Latents & First $\lfloor K/2\rfloor$ \\
\midrule[0.4pt]
\rowcolor{ifconfigfill}[0pt][0pt]
\multicolumn{2}{@{}l@{}}{\textcolor{ifconfigaccent}{\textbf{Self-Generated Probability} $\rho_k$}} \\
First 5\% of Training & $0$ (real only) \\
Next 5\% of Training & $0\rightarrow0.5$ (linear) \\
Remaining Training & $0.5$ \\
VPP2 (all steps) & $0$ (real only) \\
\bottomrule[0.8pt]
\end{tabular}
\arrayrulecolor{black}
\end{minipage}
\end{minipage}
\end{table*}

We apply inverse supervision to the sampled trajectory windows, where $z_0$ denotes each window's initial visual latent.
Noise is sampled independently for each window, and the inverse loss is averaged over windows and current-latent elements.
The inverse model call uses the visibility rules in Sec.~\ref{sec:if_architectures}, excluding clean current-observation features from its conditioning inputs.

\noindent\textbf{Separate Encoding of Real Futures.}
We encode the retained real future segment in a separate VAE call with an empty temporal cache.
Duplicating its first frame and discarding the initial single-frame latent preserves the original grouping of frames into latent positions.
Temporal dependencies within the retained segment remain intact.
OpenWAM-$\alpha$, Motus, and VPP2 encode the segment directly, while LingBot-VA precomputes the retained latent per camera for its two-future-latent configuration.
Appendix~\ref{sec:app_ablations} reports a comparison with joint encoding.

\cref{tab:app_if_configuration} lists the IF settings.
For Fast-WAM, the video backbone remains frozen, and the inverse loss updates the action expert through the action features used for reconstruction.
For VPP2, IF is applied only in Stage~1 and uses real futures throughout ($\rho_k=0$).
We use LingBot-VA's released single-transformer implementation, where we observe unusually large IF gradient norms.
We therefore set $\lambda=0.1$ to stabilize training.

\subsection{Evaluation Protocols}
\label{sec:app_evaluation}

\noindent\textbf{RoboTwin 2.0.}
We evaluate all 50 tasks under clean and randomized conditions, with 100 episodes per task and condition~\cite{chen2026robotwin2}.
The same C2R-trained policy is evaluated under both conditions.
The clean setting retains task-specific variation in object instances and poses.
The randomized setting additionally varies background textures, tabletop clutter, lighting, and table height, with evaluation backgrounds drawn from the benchmark's held-out texture set.
Initial states follow the benchmark's expert-validated sampling procedure, retaining states from which the scripted expert successfully completes the task.
Episodes terminate upon satisfying the task's success criterion or reaching its prescribed action limit, which ranges from 400 to 1{,}700 steps across tasks.
OpenWAM-$\alpha$ and Motus use the unseen instruction pool.
VPP2 uses the same fixed task-specific instruction as during training.
The Clean and All tasks rows in \cref{tab:robotwin_results} aggregate episodes across all tasks under clean and randomized evaluation, respectively.
Overall pools both evaluation conditions.
Task-group success rates aggregate randomized episodes using the assignments in \cref{tab:app_robotwin_task_groups}.
The All tasks score weights group success rates by their respective numbers of evaluation episodes.

\noindent\textbf{LIBERO-Plus.}
Policies post-trained on LIBERO are evaluated on all 10{,}030 LIBERO-Plus variants under its official one-rollout protocol~\cite{fei2026liberoplus}.
The variants are derived from the Spatial, Object, Goal, and Long suites and perturb camera viewpoints, robot initial states, language instructions, lighting, background textures, sensor noise, or object layouts while retaining the underlying manipulation tasks.
Evaluation uses the benchmark-provided initial state for each variant.
Each episode begins with 30 settling steps using zero motion and an open-gripper command.
These steps precede the policy-execution budget of 600 steps for Spatial, Object, and Goal, or 700 steps for Long.
Episodes end when the benchmark reports success or the budget is exhausted.
Category success rates aggregate the rollouts within each category, and Overall aggregates all 10{,}030 rollouts, weighting categories by their numbers of variants.

\noindent\textbf{RoboCasa GR-1.}
We evaluate 24 tasks with 50 trials per task~\cite{nvidia2025gr00tn1openfoundation}.
We use the benchmark's background-cropped egocentric RGB observations, resized and padded to $256\times256$ before model-specific preprocessing.
Predicted end-effector targets are converted into absolute arm-joint commands through damped least-squares inverse kinematics, while hand and waist targets are passed directly to the simulator.
Episodes run for at most 720 control steps at a simulated control rate of 20\,Hz and end immediately when the benchmark's task-success condition is satisfied.
An episode that terminates or reaches the step limit without success is counted as a failure.

\noindent\textbf{Sampling Protocol.}
We use Euler integration for flow-matching inference.
For a branch sampled in $N$ denoising steps, the noise levels are obtained from a uniform grid $u_i=1-i/N$ as
\begin{equation}
s_i=\frac{\gamma u_i}{1+(\gamma-1)u_i},
\qquad i=0,\ldots,N,
\end{equation}
where $\gamma$ is the noise-schedule shift and $\gamma=1$ gives uniform spacing from noise to clean samples.
Classifier-free guidance (CFG) scale $1$ denotes the unmodified conditional prediction.
\cref{tab:app_inference} summarizes the action execution and sampling parameters.
All settings are matched between each baseline and its IF counterpart.
IF introduces no additional model calls during evaluation.

\begin{table*}[htbp]
\centering
\begin{minipage}{0.94\textwidth}
\captionsetup{skip=4pt}
\caption{\textbf{Inference Configurations.}
Horizon and Executed denote the numbers of predicted actions and actions taken before replanning, respectively.
For LingBot-VA, paired execution lengths indicate the first/subsequent chunks.
Dashes indicate streams without iterative denoising.}
\label{tab:app_inference}
\small
\setlength{\tabcolsep}{0pt}
\renewcommand{\arraystretch}{1.12}
\begin{tabular}{@{}p{0.16\linewidth}p{0.20\linewidth}
>{\centering\arraybackslash}p{0.085\linewidth}
>{\centering\arraybackslash}p{0.105\linewidth}
*{6}{>{\centering\arraybackslash}p{0.075\linewidth}}@{}}
\toprule
\multirow{2}{*}{\textbf{Model}} & \multirow{2}{*}{\textbf{Benchmark}}
& \multirow{2}{*}{Horizon} & \multirow{2}{*}{Executed}
& \multicolumn{2}{c}{\textbf{Steps}}
& \multicolumn{2}{c}{\textbf{Shift} ($\gamma$)}
& \multicolumn{2}{c}{\textbf{CFG}} \\
\cmidrule(lr){5-6}\cmidrule(lr){7-8}\cmidrule(lr){9-10}
& & & & Video & Action & Video & Action & Video & Action \\
\midrule
OpenWAM-$\alpha$ & RoboTwin & 32 & 32 & 10 & 10 & 5 & 5 & 1 & 1 \\
& LIBERO-Plus & 32 & 10 & 10 & 10 & 5 & 5 & 1 & 1 \\
& RoboCasa GR-1 & 32 & 32 & 10 & 10 & 5 & 5 & 1 & 1 \\
\addlinespace[3pt]
Motus & RoboTwin & 16 & 16 & 10 & 10 & 1 & 1 & 1 & 1 \\
& LIBERO-Plus & 16 & 16 & 10 & 10 & 1 & 1 & 1 & 1 \\
& RoboCasa GR-1 & 16 & 16 & 10 & 10 & 1 & 1 & 1 & 1 \\
\addlinespace[3pt]
VPP2 & RoboTwin & 32 & 24 & -- & 10 & -- & 5 & -- & 1 \\
& LIBERO-Plus & 32 & 10 & -- & 10 & -- & 5 & -- & 1 \\
& RoboCasa GR-1 & 32 & 24 & -- & 10 & -- & 5 & -- & 1 \\
\addlinespace[3pt]
LingBot-VA & LIBERO-Plus & 16 & $12/16$ & 20 & 50 & 5 & 0.05 & 5 & 1 \\
& RoboCasa GR-1 & 16 & $8/16$ & 25 & 50 & 5 & 1 & 5 & 1 \\
\addlinespace[3pt]
Fast-WAM & LIBERO-Plus & 32 & 10 & -- & 10 & -- & 1 & -- & 1 \\
\bottomrule
\end{tabular}
\end{minipage}
\end{table*}

\definecolor{appresultaccent}{HTML}{36596F}
\definecolor{appresultfill}{HTML}{EDF3F7}
\newcommand{\appresult}[2]{\ifboolexpr{test {\ifstrequal{#1}{--}} or test {\ifstrequal{#2}{--}}}
{#1\,/\,\textcolor{appresultaccent}{#2}}{\ifdim#1pt>#2pt\relax
\textbf{#1}\,/\,\textcolor{appresultaccent}{#2}\else\ifdim#1pt<#2pt\relax
#1\,/\,\textcolor{appresultaccent}{\textbf{#2}}\else
#1\,/\,\textcolor{appresultaccent}{#2}\fi\fi}}

\begin{table*}[!t]
\centering
\begin{minipage}{0.96\textwidth}
\captionsetup{skip=4pt}
\caption{\textbf{Task Groups Used for the RoboTwin 2.0 Analysis.}}
\label{tab:app_robotwin_task_groups}
\footnotesize
\setlength{\tabcolsep}{0pt}
\renewcommand{\arraystretch}{1.12}
\arrayrulecolor{appresultaccent}
\begin{tabular}{@{}>{\raggedright\arraybackslash}p{0.25\linewidth}
>{\centering\arraybackslash}p{0.07\linewidth}
>{\raggedright\arraybackslash}p{0.68\linewidth}@{}}
\toprule[0.8pt]
\textbf{Group} & \textbf{Count} & \textbf{Task Names} \\
\midrule[0.5pt]
Grasping and Placement & 28
& Grab Roller, Hanging Mug, Lift Pot, Move Can Pot, Move Pill Bottle Pad, Move Playing Card Away, Move Stapler Pad, Pick Diverse Bottles, Pick Dual Bottles, Place A to B Left, Place A to B Right, Place Bread Basket, Place Bread Skillet, Place Burger Fries, Place Can Basket, Place Cans Plastic Box, Place Container Plate, Place Dual Shoes, Place Empty Cup, Place Fan, Place Mouse Pad, Place Object Basket, Place Object Scale, Place Object Stand, Place Phone Stand, Place Shoe, Put Bottles Dustbin, Put Object Cabinet \\
\addlinespace[4pt]
Arrangement and Stacking & 6
& Blocks Ranking RGB, Blocks Ranking Size, Stack Blocks Three, Stack Blocks Two, Stack Bowls Three, Stack Bowls Two \\
\addlinespace[4pt]
Handover & 2
& Handover Block, Handover Microphone \\
\addlinespace[4pt]
Reorientation, Shaking and Pouring & 5
& Adjust Bottle, Dump Bin Large Bin, Rotate QR Code, Shake Bottle, Shake Bottle Horizontally \\
\addlinespace[4pt]
Actuation & 6
& Click Alarm Clock, Click Bell, Open Laptop, Open Microwave, Press Stapler, Turn Switch \\
\addlinespace[4pt]
Tool Use & 3
& Beat Block Hammer, Scan Object, Stamp Seal \\
\bottomrule[0.8pt]
\end{tabular}
\end{minipage}
\end{table*}

\noindent\textbf{Model-Specific Inference.}
OpenWAM-$\alpha$ and Motus jointly denoise video and actions while keeping the observed-frame latents fixed.
VPP2 extracts video features in a single forward pass at the maximum noise level using the current observation as conditioning input.
It uses these features to denoise actions, whereas Fast-WAM uses features of the clean current observation.
LingBot-VA denoises video before actions within each chunk.
Its first chunk excludes actions associated with the initial observed frame, yielding the shorter execution lengths in \cref{tab:app_inference}.

\FloatBarrier
\section{Detailed Benchmark Results}
\label{sec:app_results}

\cref{tab:app_robotwin_c2r} reports per-task RoboTwin 2.0 results under C2R training.
\cref{tab:app_libero_detailed} breaks down LIBERO-Plus results by suite and perturbation category.
\cref{tab:app_robocasa_detailed} provides per-task RoboCasa GR-1 results.

For analysis, we group the 50 RoboTwin 2.0 tasks by their task-defining operation, assigning each task to exactly one group.
The task assignments are listed in \cref{tab:app_robotwin_task_groups}.
\emph{Put object cabinet} and \emph{Hanging mug} belong to Grasping and Placement: opening the drawer enables the target placement in the former, while the latter requires placing the mug on a support.
\emph{Handover block} is grouped by its required transfer between arms, and \emph{Press stapler} belongs to Actuation because its objective is to press the device.

\begin{table*}[!tp]
\centering
\begin{minipage}{0.96\textwidth}
\captionsetup{skip=4pt}
\caption{\textbf{Per-Task Results on RoboTwin 2.0 under C2R Training.}
Success rates (\%): baseline / \textcolor{appresultaccent}{\textbf{+ IF}}.}
\label{tab:app_robotwin_c2r}
\footnotesize
\setlength{\tabcolsep}{0pt}
\renewcommand{\arraystretch}{1.06}
\arrayrulecolor{appresultaccent}
\begin{tabular}{@{}p{0.28\linewidth}*{6}{>{\centering\arraybackslash}p{0.12\linewidth}}@{}}
\toprule[0.8pt]
\multirow{2}{*}{\textbf{Task}} & \multicolumn{2}{c}{\textcolor{appresultaccent}{\textbf{OpenWAM-$\alpha$}}} & \multicolumn{2}{c}{\textcolor{appresultaccent}{\textbf{Motus}}} & \multicolumn{2}{c}{\textcolor{appresultaccent}{\textbf{VPP2}}} \\
\cmidrule(lr{4pt}){2-3}\cmidrule(lr{4pt}){4-5}\cmidrule(lr{4pt}){6-7}
& Clean & Randomized & Clean & Randomized & Clean & Randomized \\
\midrule[0.5pt]
Adjust Bottle & \appresult{86}{100} & \appresult{51}{61} & \appresult{100}{100} & \appresult{65}{61} & \appresult{97}{100} & \appresult{28}{41} \\
Beat Block Hammer & \appresult{97}{98} & \appresult{45}{62} & \appresult{81}{77} & \appresult{30}{30} & \appresult{97}{91} & \appresult{16}{20} \\
Blocks Ranking RGB & \appresult{97}{98} & \appresult{38}{51} & \appresult{96}{90} & \appresult{67}{69} & \appresult{79}{96} & \appresult{0}{2} \\
Blocks Ranking Size & \appresult{51}{53} & \appresult{20}{29} & \appresult{35}{55} & \appresult{14}{25} & \appresult{40}{50} & \appresult{0}{0} \\
Click Alarm Clock & \appresult{99}{99} & \appresult{76}{66} & \appresult{99}{100} & \appresult{85}{88} & \appresult{97}{98} & \appresult{64}{61} \\
Click Bell & \appresult{100}{100} & \appresult{80}{87} & \appresult{100}{100} & \appresult{89}{76} & \appresult{100}{100} & \appresult{45}{43} \\
Dump Bin Large Bin & \appresult{97}{91} & \appresult{60}{63} & \appresult{92}{87} & \appresult{55}{53} & \appresult{92}{97} & \appresult{35}{49} \\
Grab Roller & \appresult{100}{100} & \appresult{40}{37} & \appresult{99}{99} & \appresult{84}{89} & \appresult{100}{100} & \appresult{70}{49} \\
Handover Block & \appresult{80}{92} & \appresult{48}{61} & \appresult{41}{44} & \appresult{18}{27} & \appresult{93}{89} & \appresult{0}{1} \\
Handover Microphone & \appresult{94}{86} & \appresult{24}{37} & \appresult{94}{94} & \appresult{48}{41} & \appresult{100}{98} & \appresult{14}{6} \\
\addlinespace[3pt]
Hanging Mug & \appresult{46}{45} & \appresult{9}{21} & \appresult{17}{20} & \appresult{1}{2} & \appresult{51}{49} & \appresult{0}{2} \\
Lift Pot & \appresult{100}{99} & \appresult{8}{20} & \appresult{79}{97} & \appresult{41}{30} & \appresult{94}{99} & \appresult{11}{8} \\
Move Can Pot & \appresult{99}{97} & \appresult{29}{39} & \appresult{87}{69} & \appresult{16}{14} & \appresult{78}{68} & \appresult{2}{4} \\
Move Pill Bottle Pad & \appresult{94}{94} & \appresult{30}{51} & \appresult{84}{86} & \appresult{25}{33} & \appresult{76}{88} & \appresult{3}{5} \\
Move Playing Card Away & \appresult{96}{96} & \appresult{49}{68} & \appresult{100}{98} & \appresult{72}{63} & \appresult{99}{97} & \appresult{34}{42} \\
Move Stapler Pad & \appresult{78}{74} & \appresult{18}{23} & \appresult{54}{49} & \appresult{5}{9} & \appresult{40}{42} & \appresult{0}{0} \\
Open Laptop & \appresult{91}{95} & \appresult{59}{67} & \appresult{84}{84} & \appresult{57}{49} & \appresult{91}{88} & \appresult{29}{32} \\
Open Microwave & \appresult{81}{74} & \appresult{6}{7} & \appresult{62}{68} & \appresult{22}{8} & \appresult{11}{52} & \appresult{4}{1} \\
Pick Diverse Bottles & \appresult{71}{77} & \appresult{68}{69} & \appresult{62}{68} & \appresult{38}{54} & \appresult{84}{86} & \appresult{7}{4} \\
Pick Dual Bottles & \appresult{74}{90} & \appresult{76}{77} & \appresult{82}{79} & \appresult{51}{62} & \appresult{96}{99} & \appresult{12}{7} \\
\addlinespace[3pt]
Place A to B Left & \appresult{89}{90} & \appresult{37}{38} & \appresult{90}{86} & \appresult{28}{46} & \appresult{59}{66} & \appresult{6}{8} \\
Place A to B Right & \appresult{84}{82} & \appresult{31}{38} & \appresult{87}{80} & \appresult{42}{41} & \appresult{40}{55} & \appresult{3}{6} \\
Place Bread Basket & \appresult{89}{92} & \appresult{77}{89} & \appresult{92}{88} & \appresult{67}{82} & \appresult{85}{91} & \appresult{11}{18} \\
Place Bread Skillet & \appresult{94}{88} & \appresult{66}{74} & \appresult{85}{92} & \appresult{46}{60} & \appresult{79}{87} & \appresult{11}{16} \\
Place Burger Fries & \appresult{100}{97} & \appresult{82}{76} & \appresult{90}{95} & \appresult{82}{93} & \appresult{93}{94} & \appresult{14}{11} \\
Place Can Basket & \appresult{80}{61} & \appresult{48}{54} & \appresult{65}{80} & \appresult{31}{38} & \appresult{52}{57} & \appresult{2}{4} \\
Place Cans Plastic Box & \appresult{100}{100} & \appresult{97}{96} & \appresult{97}{98} & \appresult{72}{82} & \appresult{93}{99} & \appresult{12}{12} \\
Place Container Plate & \appresult{99}{100} & \appresult{78}{91} & \appresult{98}{99} & \appresult{66}{81} & \appresult{96}{98} & \appresult{44}{56} \\
Place Dual Shoes & \appresult{85}{84} & \appresult{12}{21} & \appresult{62}{67} & \appresult{7}{21} & \appresult{59}{60} & \appresult{4}{3} \\
Place Empty Cup & \appresult{100}{100} & \appresult{71}{83} & \appresult{97}{98} & \appresult{51}{56} & \appresult{97}{99} & \appresult{42}{77} \\
\addlinespace[3pt]
Place Fan & \appresult{91}{94} & \appresult{39}{51} & \appresult{90}{93} & \appresult{17}{34} & \appresult{69}{88} & \appresult{6}{15} \\
Place Mouse Pad & \appresult{87}{82} & \appresult{24}{37} & \appresult{66}{62} & \appresult{14}{17} & \appresult{62}{51} & \appresult{0}{1} \\
Place Object Basket & \appresult{92}{90} & \appresult{33}{45} & \appresult{78}{86} & \appresult{51}{57} & \appresult{86}{85} & \appresult{5}{9} \\
Place Object Scale & \appresult{95}{93} & \appresult{41}{50} & \appresult{92}{84} & \appresult{44}{52} & \appresult{88}{92} & \appresult{3}{4} \\
Place Object Stand & \appresult{94}{97} & \appresult{66}{76} & \appresult{93}{94} & \appresult{52}{70} & \appresult{94}{91} & \appresult{7}{21} \\
Place Phone Stand & \appresult{86}{82} & \appresult{22}{35} & \appresult{67}{68} & \appresult{23}{22} & \appresult{75}{85} & \appresult{2}{7} \\
Place Shoe & \appresult{96}{100} & \appresult{51}{72} & \appresult{99}{99} & \appresult{56}{52} & \appresult{76}{81} & \appresult{15}{22} \\
Press Stapler & \appresult{90}{92} & \appresult{51}{55} & \appresult{93}{92} & \appresult{70}{88} & \appresult{83}{84} & \appresult{34}{28} \\
Put Bottles Dustbin & \appresult{82}{92} & \appresult{60}{64} & \appresult{61}{40} & \appresult{7}{7} & \appresult{85}{85} & \appresult{1}{0} \\
Put Object Cabinet & \appresult{39}{41} & \appresult{16}{32} & \appresult{43}{40} & \appresult{19}{18} & \appresult{38}{35} & \appresult{5}{3} \\
\addlinespace[3pt]
Rotate QR Code & \appresult{84}{84} & \appresult{10}{13} & \appresult{67}{60} & \appresult{5}{19} & \appresult{75}{85} & \appresult{0}{4} \\
Scan Object & \appresult{91}{91} & \appresult{59}{58} & \appresult{72}{70} & \appresult{26}{65} & \appresult{72}{82} & \appresult{9}{6} \\
Shake Bottle & \appresult{100}{100} & \appresult{89}{98} & \appresult{100}{100} & \appresult{83}{92} & \appresult{99}{100} & \appresult{62}{65} \\
Shake Bottle Horizontally & \appresult{100}{100} & \appresult{90}{97} & \appresult{99}{100} & \appresult{85}{91} & \appresult{98}{99} & \appresult{65}{69} \\
Stack Blocks Three & \appresult{95}{93} & \appresult{58}{68} & \appresult{86}{96} & \appresult{29}{37} & \appresult{95}{96} & \appresult{1}{4} \\
Stack Blocks Two & \appresult{100}{100} & \appresult{91}{94} & \appresult{100}{100} & \appresult{71}{87} & \appresult{99}{100} & \appresult{10}{14} \\
Stack Bowls Three & \appresult{89}{84} & \appresult{70}{73} & \appresult{78}{83} & \appresult{56}{59} & \appresult{79}{80} & \appresult{10}{31} \\
Stack Bowls Two & \appresult{99}{92} & \appresult{71}{87} & \appresult{96}{98} & \appresult{85}{87} & \appresult{94}{97} & \appresult{32}{50} \\
Stamp Seal & \appresult{85}{82} & \appresult{29}{29} & \appresult{73}{78} & \appresult{14}{19} & \appresult{86}{87} & \appresult{4}{11} \\
Turn Switch & \appresult{48}{52} & \appresult{35}{40} & \appresult{70}{64} & \appresult{54}{68} & \appresult{67}{66} & \appresult{19}{19} \\
\midrule[0.5pt]
\rowcolor{appresultfill}[0pt][0pt]
\textbf{Overall} & \appresult{87.9}{87.9} & \appresult{48.8}{56.6} & \appresult{80.7}{81.1} & \appresult{44.7}{50.5} & \appresult{79.8}{83.2} & \appresult{16.3}{19.4} \\
\bottomrule[0.8pt]
\end{tabular}
\end{minipage}
\end{table*}

\begin{table*}[!tp]
\centering
\begin{minipage}{0.96\textwidth}
\captionsetup{skip=4pt}
\caption{\textbf{LIBERO-Plus Results by Suite and Perturbation Category.}
Success rates (\%): baseline / \textcolor{appresultaccent}{\textbf{+ IF}}.
$N$ counts variants.}
\label{tab:app_libero_detailed}
\small
\setlength{\tabcolsep}{0pt}
\renewcommand{\arraystretch}{1.10}
\arrayrulecolor{appresultaccent}
\begin{tabular}{@{}p{0.09\linewidth}p{0.21\linewidth}
>{\centering\arraybackslash}p{0.06\linewidth}
*{5}{>{\centering\arraybackslash}p{0.128\linewidth}}@{}}
\toprule[0.8pt]
\textbf{Suite} & \textbf{Category} & $N$
& \textbf{OpenWAM-$\alpha$} & \textbf{Motus} & \textbf{VPP2}
& \textbf{LingBot-VA} & \textbf{Fast-WAM} \\
\midrule[0.5pt]
\textbf{Spatial} & Camera Viewpoints & 376 & \appresult{43.4}{54.5} & \appresult{70.2}{70.5} & \appresult{51.6}{49.7} & \appresult{74.7}{76.6} & \appresult{40.7}{74.7} \\
& Robot Initial States & 350 & \appresult{93.4}{97.1} & \appresult{78.6}{93.7} & \appresult{92.6}{88.3} & \appresult{85.7}{95.7} & \appresult{48.0}{80.9} \\
& Language Instructions & 390 & \appresult{98.2}{96.4} & \appresult{93.3}{99.2} & \appresult{95.4}{97.2} & \appresult{84.1}{81.3} & \appresult{60.0}{77.4} \\
& Lighting Conditions & 292 & \appresult{91.8}{93.5} & \appresult{99.0}{96.6} & \appresult{99.7}{96.6} & \appresult{96.9}{96.6} & \appresult{94.2}{99.7} \\
& Background Textures & 258 & \appresult{99.6}{99.2} & \appresult{90.7}{94.2} & \appresult{95.7}{86.0} & \appresult{90.7}{94.6} & \appresult{79.1}{86.8} \\
& Sensor Noise & 351 & \appresult{53.8}{78.9} & \appresult{58.4}{73.2} & \appresult{64.7}{54.1} & \appresult{83.2}{88.6} & \appresult{67.2}{91.2} \\
& Object Layouts & 385 & \appresult{95.1}{97.4} & \appresult{93.2}{97.9} & \appresult{97.7}{95.6} & \appresult{91.4}{96.1} & \appresult{77.9}{93.2} \\
\rowcolor{appresultfill}[0pt][0pt]
& \textbf{Overall} & 2{,}402 & \appresult{81.3}{87.5} & \appresult{82.8}{89.1} & \appresult{84.6}{80.6} & \appresult{86.2}{89.4} & \appresult{65.4}{85.8} \\
\midrule[0.35pt]
\textbf{Object} & Camera Viewpoints & 396 & \appresult{32.3}{54.3} & \appresult{65.9}{77.8} & \appresult{74.0}{71.0} & \appresult{67.7}{77.3} & \appresult{67.4}{86.1} \\
& Robot Initial States & 398 & \appresult{92.7}{97.2} & \appresult{69.3}{79.1} & \appresult{85.9}{94.2} & \appresult{80.9}{90.2} & \appresult{72.1}{80.9} \\
& Language Instructions & 354 & \appresult{98.0}{97.5} & \appresult{99.2}{99.7} & \appresult{94.1}{94.6} & \appresult{80.5}{78.8} & \appresult{91.5}{94.4} \\
& Lighting Conditions & 297 & \appresult{98.0}{99.0} & \appresult{99.0}{98.0} & \appresult{99.7}{100.0} & \appresult{94.3}{97.6} & \appresult{99.3}{100.0} \\
& Background Textures & 248 & \appresult{91.9}{96.8} & \appresult{75.8}{77.4} & \appresult{95.6}{96.4} & \appresult{86.7}{90.7} & \appresult{87.9}{87.1} \\
& Sensor Noise & 422 & \appresult{39.6}{59.5} & \appresult{50.7}{57.3} & \appresult{62.8}{63.0} & \appresult{75.1}{90.3} & \appresult{86.3}{96.0} \\
& Object Layouts & 403 & \appresult{74.7}{84.4} & \appresult{84.6}{87.3} & \appresult{91.6}{92.3} & \appresult{83.1}{90.1} & \appresult{80.1}{82.1} \\
\rowcolor{appresultfill}[0pt][0pt]
& \textbf{Overall} & 2{,}518 & \appresult{72.7}{82.3} & \appresult{76.4}{81.5} & \appresult{84.8}{86.0} & \appresult{80.3}{87.5} & \appresult{82.5}{89.2} \\
\midrule[0.35pt]
\textbf{Goal} & Camera Viewpoints & 408 & \appresult{6.6}{70.8} & \appresult{32.4}{63.7} & \appresult{54.9}{48.0} & \appresult{46.6}{66.4} & \appresult{8.6}{62.3} \\
& Robot Initial States & 409 & \appresult{40.6}{96.1} & \appresult{70.9}{89.5} & \appresult{86.8}{85.8} & \appresult{68.0}{86.6} & \appresult{42.5}{80.7} \\
& Language Instructions & 410 & \appresult{57.3}{53.4} & \appresult{84.4}{86.3} & \appresult{80.2}{80.2} & \appresult{66.3}{65.4} & \appresult{67.6}{61.0} \\
& Lighting Conditions & 279 & \appresult{98.2}{100.0} & \appresult{93.5}{97.5} & \appresult{80.3}{96.8} & \appresult{79.6}{90.7} & \appresult{92.8}{97.1} \\
& Background Textures & 281 & \appresult{74.0}{98.6} & \appresult{72.6}{80.1} & \appresult{83.3}{83.6} & \appresult{72.6}{85.1} & \appresult{72.2}{82.9} \\
& Sensor Noise & 379 & \appresult{9.5}{65.4} & \appresult{41.7}{64.9} & \appresult{60.7}{58.0} & \appresult{43.3}{75.7} & \appresult{43.0}{93.7} \\
& Object Layouts & 425 & \appresult{51.5}{67.5} & \appresult{64.5}{70.4} & \appresult{66.8}{68.2} & \appresult{59.8}{62.6} & \appresult{59.8}{68.7} \\
\rowcolor{appresultfill}[0pt][0pt]
& \textbf{Overall} & 2{,}591 & \appresult{45.0}{76.9} & \appresult{64.3}{78.0} & \appresult{72.6}{73.0} & \appresult{61.1}{74.8} & \appresult{52.7}{76.6} \\
\midrule[0.35pt]
\textbf{Long} & Camera Viewpoints & 419 & \appresult{35.6}{48.9} & \appresult{29.8}{33.4} & \appresult{34.4}{41.3} & \appresult{22.0}{41.8} & \appresult{23.9}{51.6} \\
& Robot Initial States & 393 & \appresult{84.0}{93.9} & \appresult{66.2}{79.6} & \appresult{69.2}{79.1} & \appresult{65.4}{75.6} & \appresult{48.9}{78.9} \\
& Language Instructions & 383 & \appresult{94.8}{93.0} & \appresult{86.9}{91.9} & \appresult{76.2}{79.6} & \appresult{56.1}{59.3} & \appresult{70.0}{72.8} \\
& Lighting Conditions & 274 & \appresult{90.5}{98.2} & \appresult{59.5}{70.1} & \appresult{65.7}{75.5} & \appresult{56.9}{62.8} & \appresult{65.0}{85.8} \\
& Background Textures & 289 & \appresult{79.9}{91.0} & \appresult{45.0}{48.1} & \appresult{51.6}{56.7} & \appresult{37.7}{44.3} & \appresult{40.1}{49.8} \\
& Sensor Noise & 449 & \appresult{45.7}{65.0} & \appresult{31.8}{38.5} & \appresult{34.5}{41.6} & \appresult{22.0}{39.0} & \appresult{45.7}{73.1} \\
& Object Layouts & 312 & \appresult{87.5}{94.9} & \appresult{78.5}{82.4} & \appresult{76.0}{84.9} & \appresult{69.2}{77.9} & \appresult{57.4}{82.4} \\
\rowcolor{appresultfill}[0pt][0pt]
& \textbf{Overall} & 2{,}519 & \appresult{71.4}{81.4} & \appresult{55.5}{62.2} & \appresult{56.7}{64.0} & \appresult{45.4}{56.3} & \appresult{49.1}{70.2} \\
\bottomrule[0.8pt]
\end{tabular}
\end{minipage}
\end{table*}

\begin{table*}[!tp]
\centering
\begin{minipage}{0.92\textwidth}
\captionsetup{skip=4pt}
\caption{\textbf{Per-Task Results on RoboCasa GR-1.}
Success rates (\%): baseline / \textcolor{appresultaccent}{\textbf{+ IF}}.
Novel-object tasks use Split~A.}
\label{tab:app_robocasa_detailed}
\small
\setlength{\tabcolsep}{0pt}
\renewcommand{\arraystretch}{1.12}
\arrayrulecolor{appresultaccent}
\begin{tabular}{@{}p{0.44\linewidth}*{4}{>{\centering\arraybackslash}p{0.14\linewidth}}@{}}
\toprule[0.8pt]
\textbf{Task} & \textbf{OpenWAM-$\alpha$} & \textbf{Motus}
& \textbf{VPP2} & \textbf{LingBot-VA} \\
\midrule[0.5pt]
Bottle $\to$ Cabinet (Close) & \appresult{78.0}{78.0} & \appresult{48.0}{38.0} & \appresult{68.0}{60.0} & \appresult{52.0}{44.0} \\
Can $\to$ Drawer (Close) & \appresult{84.0}{84.0} & \appresult{54.0}{56.0} & \appresult{72.0}{72.0} & \appresult{60.0}{28.0} \\
Cup $\to$ Drawer (Close) & \appresult{42.0}{26.0} & \appresult{16.0}{40.0} & \appresult{30.0}{24.0} & \appresult{34.0}{28.0} \\
Milk $\to$ Microwave (Close) & \appresult{50.0}{50.0} & \appresult{36.0}{44.0} & \appresult{50.0}{50.0} & \appresult{46.0}{38.0} \\
Potato $\to$ Microwave (Close) & \appresult{38.0}{40.0} & \appresult{0.0}{18.0} & \appresult{50.0}{42.0} & \appresult{36.0}{32.0} \\
Wine $\to$ Cabinet (Close) & \appresult{40.0}{28.0} & \appresult{18.0}{36.0} & \appresult{18.0}{24.0} & \appresult{42.0}{56.0} \\
\addlinespace[3pt]
Novel Object: Cutting Board $\to$ Basket & \appresult{64.0}{60.0} & \appresult{34.0}{50.0} & \appresult{68.0}{58.0} & \appresult{18.0}{42.0} \\
Novel Object: Cutting Board $\to$ Cardboard Box & \appresult{56.0}{50.0} & \appresult{24.0}{24.0} & \appresult{60.0}{54.0} & \appresult{38.0}{34.0} \\
Novel Object: Cutting Board $\to$ Pan & \appresult{72.0}{74.0} & \appresult{42.0}{62.0} & \appresult{84.0}{88.0} & \appresult{40.0}{50.0} \\
Novel Object: Cutting Board $\to$ Pot & \appresult{52.0}{64.0} & \appresult{22.0}{48.0} & \appresult{58.0}{56.0} & \appresult{40.0}{54.0} \\
Novel Object: Cutting Board $\to$ Tiered Basket & \appresult{38.0}{52.0} & \appresult{18.0}{20.0} & \appresult{42.0}{54.0} & \appresult{26.0}{24.0} \\
\addlinespace[3pt]
Novel Object: Placemat $\to$ Basket & \appresult{48.0}{56.0} & \appresult{30.0}{36.0} & \appresult{50.0}{52.0} & \appresult{26.0}{38.0} \\
Novel Object: Placemat $\to$ Bowl & \appresult{42.0}{38.0} & \appresult{18.0}{38.0} & \appresult{52.0}{56.0} & \appresult{32.0}{38.0} \\
Novel Object: Placemat $\to$ Plate & \appresult{48.0}{42.0} & \appresult{30.0}{26.0} & \appresult{60.0}{70.0} & \appresult{36.0}{34.0} \\
Novel Object: Placemat $\to$ Tiered Shelf & \appresult{32.0}{36.0} & \appresult{24.0}{14.0} & \appresult{12.0}{26.0} & \appresult{18.0}{22.0} \\
\addlinespace[3pt]
Novel Object: Plate $\to$ Bowl & \appresult{62.0}{36.0} & \appresult{28.0}{28.0} & \appresult{70.0}{68.0} & \appresult{38.0}{44.0} \\
Novel Object: Plate $\to$ Cardboard Box & \appresult{48.0}{46.0} & \appresult{34.0}{32.0} & \appresult{60.0}{72.0} & \appresult{30.0}{36.0} \\
Novel Object: Plate $\to$ Pan & \appresult{52.0}{58.0} & \appresult{26.0}{36.0} & \appresult{70.0}{76.0} & \appresult{36.0}{40.0} \\
Novel Object: Plate $\to$ Plate & \appresult{68.0}{70.0} & \appresult{30.0}{52.0} & \appresult{78.0}{74.0} & \appresult{46.0}{54.0} \\
\addlinespace[3pt]
Novel Object: Tray $\to$ Cardboard Box & \appresult{58.0}{48.0} & \appresult{36.0}{48.0} & \appresult{72.0}{66.0} & \appresult{36.0}{42.0} \\
Novel Object: Tray $\to$ Plate & \appresult{64.0}{60.0} & \appresult{44.0}{56.0} & \appresult{66.0}{70.0} & \appresult{50.0}{54.0} \\
Novel Object: Tray $\to$ Pot & \appresult{68.0}{68.0} & \appresult{40.0}{56.0} & \appresult{70.0}{72.0} & \appresult{48.0}{56.0} \\
Novel Object: Tray $\to$ Tiered Basket & \appresult{46.0}{42.0} & \appresult{26.0}{28.0} & \appresult{52.0}{56.0} & \appresult{42.0}{44.0} \\
Novel Object: Tray $\to$ Tiered Shelf & \appresult{42.0}{32.0} & \appresult{8.0}{14.0} & \appresult{36.0}{32.0} & \appresult{14.0}{32.0} \\
\midrule[0.5pt]
\rowcolor{appresultfill}[0pt][0pt]
\textbf{Overall} & \appresult{53.8}{51.6} & \appresult{28.6}{37.5} & \appresult{56.2}{57.2} & \appresult{36.8}{40.2} \\
\bottomrule[0.8pt]
\end{tabular}
\end{minipage}
\end{table*}

\FloatBarrier
\section{Real-World Experiments}
\label{sec:app_real_world}

\subsection{Data}
\label{sec:app_real_world_data}

\begin{figure*}[htbp]
\centering
\includegraphics[width=\textwidth]{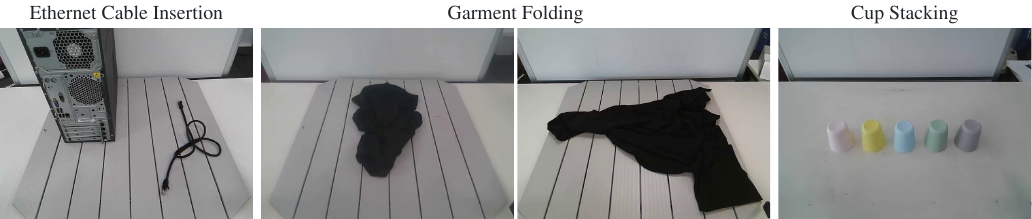}
\caption{\textbf{Real-World Training Data.}
Initial observations from the three tasks, including two garment configurations.}
\label{fig:app_training_data}
\end{figure*}

We use 1{,}200 demonstration episodes for Ethernet cable insertion, 400 for cup stacking, and 700 for garment folding on the AgileX PiPER platform.
Each episode contains RGB observations from an external camera and two wrist-mounted cameras, robot states, recorded actions, and a task instruction.
All three camera views have a resolution of $640\times480$.
The same demonstrations are used to post-train $\pi_{0.5}$ and all OpenWAM-$\alpha$ variants.
Each task uses a fixed language instruction during training and evaluation.
\cref{fig:app_training_data} shows initial observations from the demonstrations.

\noindent\textbf{Ethernet Cable Insertion.}
All demonstrations use black Ethernet cables, with variation in their tabletop positions, connector orientations, and coiled configurations.
The computer and target Ethernet port remain fixed.
The demonstrations cover cable pickup, transfer between grippers, connector alignment with the port, and insertion.

\noindent\textbf{Garment Folding.}
All demonstrations use black shirts, with initial states ranging from crumpled piles to partially spread or folded configurations at different positions and orientations.
The two arms arrange the garment, fold the sleeves inward, and fold the body into a compact rectangle.

\noindent\textbf{Cup Stacking.}
In all demonstrations, the cups initially face downward in a single row on the table, with variation in color order and spacing.
The two arms form and combine partial stacks, then turn over the nested cups and place the stack on the table.

\subsection{Training and Inference}
\label{sec:app_real_world_training}

\noindent\textbf{Post-Training.}
We post-train a separate policy for each task using its corresponding demonstrations.
\cref{tab:app_real_world_training} summarizes the training settings.
OpenWAM-$\alpha$ keeps its VAE and text encoder frozen, and its baseline and IF variants share the same data, pretrained initialization, and optimization settings.
We use the default IF configuration in Appendix~\ref{sec:app_implementation}.

\noindent\textbf{Inference.}
\cref{tab:app_real_world_inference} summarizes the inference settings for the final 30k-step checkpoints.
All policies run on the same NVIDIA H100 GPU.
OpenWAM-$\alpha$ denoises video and actions synchronously and converts predicted end-effector targets to joint commands through inverse kinematics.
All policies use synchronous execution, with action commands issued at 30\,Hz for garment folding and cup stacking, and 26\,Hz for Ethernet cable insertion.

\begin{table*}[htbp]
\centering
\begin{tabular}{@{}p{0.48\textwidth}@{\hspace{0.04\textwidth}}p{0.48\textwidth}@{}}
\begin{minipage}[t]{\linewidth}
\captionsetup{skip=0pt}
\captionof{table}{\textbf{Real-World Post-Training Settings.}
OpenWAM-$\alpha$ settings apply to both the baseline and IF.}
\label{tab:app_real_world_training}
\end{minipage}
&
\begin{minipage}[t]{\linewidth}
\captionsetup{skip=0pt}
\captionof{table}{\textbf{Real-World Inference Settings.}
Resolution is per view for $\pi_{0.5}$ and for the combined canvas for OpenWAM-$\alpha$, in height $\times$ width.}
\label{tab:app_real_world_inference}
\end{minipage}
\\[5pt]
\begin{minipage}[t]{\linewidth}
\vspace{0pt}
\small
\setlength{\tabcolsep}{0pt}
\renewcommand{\arraystretch}{1.12}
\arrayrulecolor{black}
\begin{tabular}{@{}p{0.44\linewidth}*{2}{>{\centering\arraybackslash}p{0.28\linewidth}}@{}}
\toprule
\textbf{Setting} & $\boldsymbol{\pi}_{0.5}$ & \textbf{OpenWAM-$\alpha$} \\
\midrule
Trainable Components & Full Model & Video + Action \\
Optimizer & AdamW & AdamW \\
Batch & 64 & 64 \\
Optimizer Steps & 30k & 30k \\
Peak LR & $5\times10^{-5}$ & $1\times10^{-4}$ \\
Minimum LR & $5\times10^{-6}$ & $1\times10^{-6}$ \\
LR Schedule & Cosine & Cosine \\
Warmup Steps & 1{,}000 & 1{,}500 \\
Weight Decay & $10^{-10}$ & 0.01 \\
Image Augmentation & Native & Color jitter \\
\bottomrule
\end{tabular}
\par\smallskip
{\footnotesize\raggedright
OpenWAM-$\alpha$ uses color jitter with brightness, contrast, and saturation strengths of 0.2 each.\par}
\end{minipage}
&
\begin{minipage}[t]{\linewidth}
\vspace{0pt}
\small
\setlength{\tabcolsep}{0pt}
\renewcommand{\arraystretch}{1.12}
\arrayrulecolor{black}
\begin{tabular}{@{}p{0.44\linewidth}*{2}{>{\centering\arraybackslash}p{0.28\linewidth}}@{}}
\toprule
\textbf{Setting} & $\boldsymbol{\pi}_{0.5}$ & \textbf{OpenWAM-$\alpha$} \\
\midrule
Image Resolution & $224\times224$ & $384\times320$ \\
Control Space & Joint & End-effector \\
Action Horizon & 50 & 32 \\
Executed Actions & 25 & 32 \\
Solver & Euler & Euler \\
Sampling Steps & 10 & 10 \\
Schedule Shift & 1 & 5 \\
CFG Scale & -- & 1 \\
\bottomrule
\end{tabular}
\end{minipage}
\end{tabular}
\end{table*}

\subsection{Evaluation Protocol}
\label{sec:app_real_world_evaluation}
\begingroup
\setlength{\parskip}{0pt}

\noindent\textbf{Evaluation Conditions.}
We evaluate ID and OOD conditions using the same robot, cameras, and workspace.
Garment folding uses a training-style black shirt in ID evaluation and an unseen white shirt of the same cut, size, and fabric in OOD evaluation.
For cup stacking, ID evaluation retains the single-row arrangement used in training, while OOD evaluation uses randomized initial layouts.
Cable insertion uses a training-style black cable in ID evaluation and an unseen blue cable of the same brand, series, length, wire gauge, and connector housing in OOD evaluation.
The computer and target port remain fixed.
Each task uses the same ID and OOD objects across trials.

\noindent\textbf{Trial Organization.}
Each model is evaluated on 20 valid trials per task and condition, covering varied initial states.
The wall-clock limits are 240\,s for garment folding and 90\,s for both cup stacking and cable insertion, shared across models and evaluation conditions.

\noindent\textbf{Success Criteria and Scoring.}
A trial succeeds when the complete task-specific terminal state is maintained for at least two seconds within the time budget, with the grippers released and withdrawn.
For garment folding, the sleeves and both sides must be tucked inward, with the body folded over at least once to form a flat, compact rectangle.
For cup stacking, all cups must be nested into a single stack.
For cable insertion, the connector must be fully seated in the designated port and remain inserted after release.
An operator scores each rollout against these criteria, with video recordings used for review.
All task actions are generated by the policy, and the operator resets the scene between trials.
Policy failures and timeouts count as failures.
Trials invalidated by external technical interruptions or setup errors are retained in the records and repeated.
We report the fraction of successful valid trials for each task and condition and average the three task success rates separately for ID and OOD evaluation.

\endgroup

\FloatBarrier
\section{Extended Ablation Studies}
\label{sec:app_ablations}

\subsection{Inverse-Supervision Variants}
\label{sec:app_supervision_ablation}

\cref{tab:inverse_supervision_ablation} examines the source of inverse conditioning and the gradient path through future generation.
We compare a forward-only baseline, inverse reconstruction from real futures, and reconstruction from mixed real and self-generated futures with or without stop-gradient.
The mixed-future variants use the same future-generation and mixing schedules described in Appendix~\ref{sec:app_implementation}.

All runs start from the same pretrained OpenWAM-$\alpha$ checkpoint and use RoboTwin 2.0 C2R data.
Unlike the main configuration, these ablations disable color jitter.
We evaluate final checkpoints on all 50 tasks under clean and randomized conditions (50 episodes per task and condition).

\subsection{Encoding of Future Observations}
\label{sec:app_future_encoding}

\noindent
\begin{minipage}[t]{0.56\linewidth}
\vspace{0pt}
\cref{tab:app_future_encoding} compares joint and separate encoding for Motus under the same post-training and inference settings.
Both retain near-future masking and are evaluated on all 10{,}030 LIBERO-Plus task variants.
Separate encoding improves the success rate from $75.6\%$ to $77.6\%$, showing a benefit beyond masking latent positions alone.
\end{minipage}\hfill
\begin{minipage}[t]{0.40\linewidth}
\vspace{0pt}
\centering
\captionsetup{type=table,hypcap=false,skip=4pt,justification=raggedright,singlelinecheck=false}
\captionof{table}{\textbf{Future Encoding on Motus.}}
\label{tab:app_future_encoding}
\definecolor{ifencodingaccent}{HTML}{36596F}
\definecolor{ifencodingfill}{HTML}{EDF3F7}
\small
\setlength{\tabcolsep}{0pt}
\setlength{\aboverulesep}{1.5pt}
\setlength{\belowrulesep}{1.5pt}
\renewcommand{\arraystretch}{1.14}
\arrayrulecolor{black!65}
\begin{tabular}{@{}
>{\raggedright\arraybackslash\hspace{4pt}}p{0.55\linewidth}
>{\centering\arraybackslash}p{0.45\linewidth}@{}}
\toprule[0.6pt]
Encoding & LIBERO-Plus $\uparrow$ \\
\midrule[0.35pt]
Joint & 75.6 \\
\rowcolor{ifencodingfill}[0pt][0pt]
Separate & \textcolor{ifencodingaccent}{\textbf{77.6}} \\
\bottomrule[0.6pt]
\end{tabular}
\arrayrulecolor{black}
\end{minipage}
\par\medskip

\FloatBarrier
\section{Computational Cost Analysis}
\label{sec:app_compute}

\subsection{FLOP Accounting}
\label{sec:app_flop_accounting}

We estimate cumulative training FLOPs from operation counts and training budgets and normalize them to the corresponding model's baseline on the same benchmark.
Training with IF involves computing the native objective, generating futures, and performing inverse updates:
\begin{equation}
F_{\mathrm{IF}}
= F_{\mathrm{native}}
+ F_{\mathrm{generation}}
+ F_{\mathrm{inverse}}.
\label{eq:app_flop_decomposition}
\end{equation}
Here, $F_{\mathrm{native}}$ includes the forward and backward passes for the original objective.
$F_{\mathrm{generation}}$ accounts for sampling the futures used by IF, and $F_{\mathrm{inverse}}$ includes input preparation and the forward and backward passes for inverse reconstruction.
Stop-gradient makes future generation a forward-only computation.
We accumulate each component according to its frequency and batch size during training, using the configurations in Appendix~\ref{sec:app_implementation} and \cref{tab:app_if_configuration}.

We count matrix multiplication, convolution, and attention operations along the corresponding computation paths, including activation recomputation where used.
Forward computations through frozen components are included.
The reported relative cost is $R=F_{\mathrm{IF}}/F_{\mathrm{baseline}}$, where $F_{\mathrm{baseline}}$ denotes the training FLOPs for the native objective alone.
These ratios quantify arithmetic computation rather than elapsed training time.

For VPP2, the baseline includes both video adaptation and action post-training:
\begin{align}
F_{\mathrm{baseline}}^{\mathrm{VPP2}} &= N_v B_v f_v + N_a B_a f_a, \\
F_{\mathrm{IF}}^{\mathrm{VPP2}} &= F_{\mathrm{baseline}}^{\mathrm{VPP2}} + p N_v r B_v f_{\mathrm{inv}}.
\end{align}
Here, $f_v$, $f_a$, and $f_{\mathrm{inv}}$ denote per-sample FLOPs for video training, action training, and inverse reconstruction, respectively.
Both stages use 10{,}000 optimizer steps, with $B_v=64$ and $B_a=256$.
Inverse reconstruction is applied only in the video stage, with $p=0.2$ and $r=1/4$.
VPP2 uses real futures, so its future-generation cost is zero.

\subsection{Cost Breakdown}
\label{sec:app_cost_breakdown}

\cref{tab:app_compute_breakdown} separates future generation from inverse updates, alongside the total relative FLOPs reported in \crefrange{tab:robotwin_results}{tab:robocasa_gr1_results}.
The two additional components are expressed as percentages of baseline training FLOPs.

\begin{table}[ht]
\centering
\begin{minipage}{0.78\columnwidth}
\captionsetup{skip=4pt}
\caption{\textbf{Training FLOP Breakdown.}
Generation and inverse costs are percentages of baseline FLOPs.
Total is the ratio of full training FLOPs to the baseline.}
\label{tab:app_compute_breakdown}
\definecolor{ifcostaccent}{HTML}{36596F}
\definecolor{ifcostfill}{HTML}{EDF3F7}
\small
\setlength{\tabcolsep}{0pt}
\renewcommand{\arraystretch}{1.14}
\arrayrulecolor{ifcostaccent}
\begin{tabular}{@{}p{0.27\linewidth}
>{\centering\arraybackslash}p{0.21\linewidth}
>{\centering\arraybackslash}p{0.21\linewidth}
>{\centering\arraybackslash}p{0.15\linewidth}
>{\centering\arraybackslash}p{0.16\linewidth}@{}}
\toprule[0.8pt]
\textbf{Model} & \textbf{Benchmark}
& \textbf{Generation} & \textbf{Inverse} & \textbf{Total} \\
\midrule[0.5pt]
OpenWAM-$\alpha$ & C2R & 1.52 & 3.16 & 1.05$\times$ \\
& LIBERO & 1.52 & 3.16 & 1.05$\times$ \\
& GR-1 & 0.75 & 1.61 & 1.02$\times$ \\
\midrule[0.35pt]
Motus & C2R & 2.11 & 5.93 & 1.08$\times$ \\
& LIBERO & 2.12 & 3.42 & 1.06$\times$ \\
& GR-1 & 2.11 & 3.40 & 1.06$\times$ \\
\midrule[0.35pt]
VPP2 & C2R & 0.00 & 1.90 & 1.02$\times$ \\
& LIBERO & 0.00 & 1.90 & 1.02$\times$ \\
& GR-1 & 0.00 & 1.92 & 1.02$\times$ \\
\midrule[0.35pt]
LingBot-VA & LIBERO & 0.48 & 0.38 & 1.01$\times$ \\
& GR-1 & 0.76 & 0.52 & 1.01$\times$ \\
\midrule[0.35pt]
Fast-WAM & LIBERO & 1.11 & 1.21 & 1.02$\times$ \\
\bottomrule[0.8pt]
\end{tabular}
\arrayrulecolor{black}
\end{minipage}
\end{table}

For OpenWAM-$\alpha$ on C2R and LIBERO, inverse updates account for approximately two thirds of the additional FLOPs and future generation for one third.
The balance differs for LingBot-VA on LIBERO, where future generation contributes 0.48\% of baseline FLOPs and inverse updates contribute 0.38\%.
Thus, the total overhead depends on both the cost of the added operations and the scale of each model's native training computation.
Applying IF intermittently to a subset of the training batch limits both contributions, while few-step sampling and stop-gradient further reduce future-generation costs.

Inverse reconstruction and the additional future generation are used only during training.
Deployment follows each WAM's original inference procedure, so IF adds no inference-time computation.

\FloatBarrier


\begin{thebibliography}{35}
\providecommand{\natexlab}[1]{#1}
\providecommand{\url}[1]{\texttt{#1}}
\expandafter\ifx\csname urlstyle\endcsname\relax
\providecommand{\doi}[1]{doi: #1}\else
\providecommand{\doi}{doi: \begingroup \urlstyle{rm}\Url}\fi

\bibitem[Shen et~al.(2025)Shen, Wei, Du, Liang, Lu, Yang, Zheng, and
Guo]{shen2025videovlavideogeneratorsgeneralizable}
Yichao Shen, Fangyun Wei, Zhiying Du, Yaobo Liang, Yan Lu, Jiaolong Yang,
Nanning Zheng, and Baining Guo.
\newblock Videovla: Video generators can be generalizable robot manipulators.
\newblock In \emph{Advances in Neural Information Processing Systems},
volume~38, 2025.
\newblock URL \url{https://arxiv.org/abs/2512.06963}.

\bibitem[Ye et~al.(2026)Ye, Ge, Zheng, Gao, Yu, Kurian, Indupuru, Tan, Zhu,
Xiang, Malik, Lee, Liang, Ranawaka, Gu, Xu, Wang, Hu, Narayan, Bjorck, Wang,
Kim, Niu, Zheng, Xie, Wu, Wang, Julian, Xu, Du, Chebotar, Reed, Kautz, Zhu,
Fan, and Jang]{ye2026worldactionmodelszeroshot}
Seonghyeon Ye, Yunhao Ge, Kaiyuan Zheng, Shenyuan Gao, Sihyun Yu, George
Kurian, Suneel Indupuru, You~Liang Tan, Chuning Zhu, Jiannan Xiang, Ayaan
Malik, Kyungmin Lee, William Liang, Nadun Ranawaka, Jiasheng Gu, Yinzhen Xu,
Guanzhi Wang, Fengyuan Hu, Avnish Narayan, Johan Bjorck, Jing Wang, Gwanghyun
Kim, Dantong Niu, Ruijie Zheng, Yuqi Xie, Jimmy Wu, Qi~Wang, Ryan Julian,
Danfei Xu, Yilun Du, Yevgen Chebotar, Scott Reed, Jan Kautz, Yuke Zhu,
Linxi~"Jim" Fan, and Joel Jang.
\newblock World action models are zero-shot policies.
\newblock arXiv preprint arXiv:2602.15922, 2026.
\newblock URL \url{https://arxiv.org/abs/2602.15922}.

\bibitem[Zhu et~al.(2025)Zhu, Yu, Feng, Burchfiel, Shah, and Gupta]{zhu2025uwm}
Chuning Zhu, Raymond Yu, Siyuan Feng, Benjamin Burchfiel, Paarth Shah, and
Abhishek Gupta.
\newblock {Unified World Models: Coupling Video and Action Diffusion for
Pretraining on Large Robotic Datasets}.
\newblock In \emph{Proceedings of Robotics: Science and Systems}, 2025.
\newblock \doi{10.15607/RSS.2025.XXI.015}.
\newblock URL \url{https://roboticsproceedings.org/rss21/p015.html}.

\bibitem[Kim et~al.(2026{\natexlab{a}})Kim, Gao, Lin, Lin, Ge, Lam, Liang,
Song, Liu, Finn, and Gu]{kim2026cosmospolicy}
Moo~Jin Kim, Yihuai Gao, Tsung-Yi Lin, Yen-Chen Lin, Yunhao Ge, Grace Lam,
Percy Liang, Shuran Song, Ming-Yu Liu, Chelsea Finn, and Jinwei Gu.
\newblock {Cosmos Policy: Fine-Tuning Video Models for Visuomotor Control and
Planning}.
\newblock arXiv preprint arXiv:2601.16163, 2026{\natexlab{a}}.
\newblock URL \url{https://arxiv.org/abs/2601.16163}.

\bibitem[Tian et~al.(2025)Tian, Yang, Zeng, Wang, Lin, Dong, and
Pang]{tian2025seer}
Yang Tian, Sizhe Yang, Jia Zeng, Ping Wang, Dahua Lin, Hao Dong, and Jiangmiao
Pang.
\newblock {Predictive Inverse Dynamics Models are Scalable Learners for Robotic
Manipulation}.
\newblock In \emph{International Conference on Learning Representations}, 2025.
\newblock URL \url{https://arxiv.org/abs/2412.15109}.

\bibitem[Hu et~al.(2025)Hu, Guo, Wang, Chen, Wang, Zhang, Sreenath, Lu, and
Chen]{hu2025vpp}
Yucheng Hu, Yanjiang Guo, Pengchao Wang, Xiaoyu Chen, Yen-Jen Wang, Jianke
Zhang, Koushil Sreenath, Chaochao Lu, and Jianyu Chen.
\newblock {Video Prediction Policy: A Generalist Robot Policy with Predictive
Visual Representations}.
\newblock In \emph{Proceedings of the 42nd International Conference on Machine
Learning}, volume 267 of \emph{Proceedings of Machine Learning Research},
pages 24328--24346, 2025.
\newblock URL \url{https://proceedings.mlr.press/v267/hu25g.html}.

\bibitem[Zhang et~al.(2025)Zhang, Liu, Qi, Wang, Yu, Zhang, Dong, He, Wang,
Zhang, Yi, Zeng, and Jin]{zhang2025dreamvla}
Wenyao Zhang, Hongsi Liu, Zekun Qi, Yunnan Wang, XinQiang Yu, Jiazhao Zhang,
Runpei Dong, Jiawei He, He~Wang, Zhizheng Zhang, Li~Yi, Wenjun Zeng, and Xin
Jin.
\newblock {DreamVLA: A Vision-Language-Action Model Dreamed with Comprehensive
World Knowledge}.
\newblock In \emph{Advances in Neural Information Processing Systems},
volume~38, 2025.
\newblock \doi{10.52202/085713-0818}.
\newblock URL
\url{https://papers.neurips.cc/paper_files/paper/2025/hash/22d4f952efa13970f0b1ffb22170d416-Abstract-Conference.html}.

\bibitem[Sun et~al.(2026{\natexlab{a}})Sun, Zhang, Qi, Ren, Liu, Zhu, Sun, Jin,
and Chen]{sun2026vlajepa}
Jingwen Sun, Wenyao Zhang, Zekun Qi, Shaojie Ren, Zezhi Liu, Hanxin Zhu,
Guangzhong Sun, Xin Jin, and Zhibo Chen.
\newblock {VLA-JEPA: Enhancing Vision-Language-Action Model with Latent World
Model}.
\newblock In \emph{European Conference on Computer Vision}, 2026{\natexlab{a}}.
\newblock URL \url{https://arxiv.org/abs/2602.10098}.

\bibitem[Wang et~al.(2026)Wang, Huang, Li, Zhang, Liang, Jin, Chen, Chi, Zhou,
Yu, Wang, Rui, Yao, Yuan, Shen, Zhu, Zhu, Gao, Chi, He, Zhang, Dong, Shao,
and Zhao]{wang2026openwamopenmodularexploration}
Yuran Wang, Siqiao Huang, Mingleyang Li, Chenhao Zhang, Jiaqi Liang, Weiyang
Jin, Yue Chen, Xuemin Chi, Donghao Zhou, Qize Yu, Yu-Kai Wang, Yuhan Rui,
Shenzhe Yao, Zhen Yuan, Zhenhao Shen, Kefei Zhu, Zijie Zhu, Ning Gao, Xiaowei
Chi, Guanqi He, Shanghang Zhang, Hao Dong, Lin Shao, and Hang Zhao.
\newblock Openwam: An open, modular exploration towards systematic world-action
model pretraining.
\newblock arXiv preprint arXiv:2609.07398, 2026.
\newblock URL \url{https://arxiv.org/abs/2609.07398}.

\bibitem[Bi et~al.(2026{\natexlab{a}})Bi, Zhou, Tang, Pang, Huang, Liu, Wang,
Huang, Wang, Cheng, Zhao, Li, Tan, Liu, Wan, Liu, Zhao, Bao, and
Zhu]{bi2026motus2selfevolvinggeneralworld}
Hongzhe Bi, Zihao Zhou, Yihang Tang, Jingrui Pang, Shuhe Huang, Haitian Liu,
Runqing Wang, Shuai Huang, Yichen Wang, Yiming Cheng, Ruowen Zhao, Zhenghua
Li, Hengkai Tan, Xiaolong Liu, Jinhui Wan, Jiabao Liu, Min Zhao, Fan Bao, and
Jun Zhu.
\newblock Motus2: A self-evolving general world model for dexterous
manipulation.
\newblock arXiv preprint arXiv:2608.30237, 2026{\natexlab{a}}.
\newblock URL \url{https://arxiv.org/abs/2608.30237}.

\bibitem[Guo et~al.(2026)Guo, Yan, Zhong, Zhang, Yang, Lu, Chen, Wang, Deng,
Yang, Yuan, Liu, Ban, Zhu, Liu, Feng, Li, and
Chen]{guo2026videopredictionpolicy2}
Yanjiang Guo, Haodong Yan, Zhide Zhong, Zhongru Zhang, Qingyuan Yang, Qingzhou
Lu, Xiaoyu Chen, Yen-Jen Wang, Shuying Deng, Chenghan Yang, Puzhen Yuan,
Chenxin Liu, Tun Ban, Xiang Zhu, Yichen Liu, Kun Feng, Haoang Li, and Jianyu
Chen.
\newblock Video prediction policy 2: Predict better, act better.
\newblock arXiv preprint arXiv:2610.10270, 2026.
\newblock URL \url{https://arxiv.org/abs/2610.10270}.

\bibitem[Team et~al.(2026)Team, Ye, Ma, Wang, Ni, Ye, Huang, Li, Zhao, Yan, Li,
Lu, Wang, Yu, Hu, Deng, Liu, Tian, Wang, Zhou, Xu, Chen, Wang, Zeng, Chang,
Ye, Wu, Wu, and Zhu]{gigaworldteam2026gigaworldpolicy05fasterstrongerwam}
GigaWorld Team, Angen Ye, Angyuan Ma, Boyuan Wang, Chaojun Ni, Fangzheng Ye,
Guan Huang, Guo Li, Guosheng Zhao, Haodong Yan, Hengtao Li, Jiwen Lu, Kai
Wang, Mingming Yu, Qitang Hu, Qiuping Deng, Songling Liu, Xiaoyu Tian,
Xiaofeng Wang, Xinyu Zhou, Xiuwei Xu, Xinze Chen, Yang Wang, Yejun Zeng,
Yifan Chang, Yun Ye, Zhenyu Wu, Zhanqian Wu, and Zheng Zhu.
\newblock Gigaworld-policy-0.5: A faster and stronger wam empowered by
autoresearch.
\newblock arXiv preprint arXiv:2607.13960, 2026.
\newblock URL \url{https://arxiv.org/abs/2607.13960}.

\bibitem[Yuan et~al.(2026)Yuan, Dong, Liu, and
Zhao]{yuan2026fastwamworldactionmodels}
Tianyuan Yuan, Zibin Dong, Yicheng Liu, and Hang Zhao.
\newblock Fast-wam: Do world action models need test-time future imagination?
\newblock arXiv preprint arXiv:2603.16666, 2026.
\newblock URL \url{https://arxiv.org/abs/2603.16666}.

\bibitem[Lin et~al.(2026)Lin, He, Bao, Zhao, Li, Wang, Wang, Chi, and
Zhang]{lin2026jepawam}
Yihan Lin, Jiawei He, Shifeng Bao, Chen Zhao, Yang Li, Xiaobo Wang, Yan Wang,
Cheng Chi, and Jing Zhang.
\newblock {JEPA-WAM: Learning Vision-Language-Action Policies with
Joint-Embedding World Modeling}.
\newblock arXiv preprint arXiv:2608.09381, 2026.
\newblock URL \url{https://arxiv.org/abs/2608.09381}.

\bibitem[Kang et~al.(2025)Kang, Yue, Lu, Lin, Zhao, Wang, Huang, and
Feng]{kang2025phyworld}
Bingyi Kang, Yang Yue, Rui Lu, Zhijie Lin, Yang Zhao, Kaixin Wang, Gao Huang,
and Jiashi Feng.
\newblock {How Far Is Video Generation from World Model: A Physical Law
Perspective}.
\newblock In \emph{Proceedings of the 42nd International Conference on Machine
Learning}, volume 267 of \emph{Proceedings of Machine Learning Research},
pages 28991--29017. PMLR, 2025.
\newblock URL \url{https://proceedings.mlr.press/v267/kang25g.html}.

\bibitem[Tan et~al.(2026)Tan, Xu, Tao, Hong, Feng, and
Du]{tan2026latentworldmodels}
Kaizhen Tan, Xin Xu, Siru Tao, Hanzhe Hong, Yang Feng, and Heqing Du.
\newblock {What Can Latent World Models Know? Physical Parameter
Identifiability in Multimodal Predictive Representations}.
\newblock arXiv preprint arXiv:2607.27017, 2026.
\newblock URL \url{https://arxiv.org/abs/2607.27017}.

\bibitem[He et~al.(2026)He, Ding, and Yang]{he2026oneworld}
Ke~He, Yichen Ding, and Bin Yang.
\newblock {OneWorld: Learning Consistent Physics Across Actions in World
Models}.
\newblock arXiv preprint arXiv:2609.30946, 2026.
\newblock URL \url{https://arxiv.org/abs/2609.30946}.

\bibitem[Zhang et~al.(2026)Zhang, Xu, Dhafer, Yue, Dong, and
Hao]{zhang2026embodiedinterpretability}
Hanxin Zhang, Mingshuo Xu, Abdulqader Dhafer, Shigang Yue, Hongbiao Dong, and
Zhou~Daniel Hao.
\newblock {Embodied Interpretability: Linking Causal Understanding to
Generalization in Vision-Language-Action Models}.
\newblock In \emph{Proceedings of the 43rd International Conference on Machine
Learning}, volume 306 of \emph{Proceedings of Machine Learning Research},
pages 159526--159549. PMLR, 2026.
\newblock URL \url{https://proceedings.mlr.press/v306/zhang26gz.html}.

\bibitem[Sun et~al.(2026{\natexlab{b}})Sun, Zhuang, Negrete, Coldea, Liang,
Zhang, Liu, Zeng, Li, Wang, Miao, and Rakita]{sun2026afp}
Xiatao Sun, Yuan Zhuang, Mateo Sanchez~Lopez Negrete, Matei-Victor Coldea, Chen
Liang, Haoyang Zhang, Che Liu, Ziyao Zeng, Shawn Li, Qian Wang, Fei Miao, and
Daniel Rakita.
\newblock {Artificial Foveated Perception for Mitigating Shortcut Learning in
Robotic Foundation Models}.
\newblock arXiv preprint arXiv:2607.10655, 2026{\natexlab{b}}.
\newblock URL \url{https://arxiv.org/abs/2607.10655}.

\bibitem[Xing et~al.(2025)Xing, Luo, Xie, Gao, Shen, and
Song]{xing2025shortcut}
Youguang Xing, Xu~Luo, Junlin Xie, Lianli Gao, Heng~Tao Shen, and Jingkuan
Song.
\newblock {Shortcut Learning in Generalist Robot Policies: The Role of Dataset
Diversity and Fragmentation}.
\newblock In \emph{Proceedings of the 9th Conference on Robot Learning}, volume
305 of \emph{Proceedings of Machine Learning Research}, pages 3239--3266.
PMLR, 2025.
\newblock URL \url{https://proceedings.mlr.press/v305/xing25a.html}.

\bibitem[Gerigk et~al.(2026)Gerigk, Aspuru-Takata, Wu, Mohammadi, Zheng, and
Gilitschenski]{gerigk2026taskscrubbing}
Jasper Gerigk, Kenzo Aspuru-Takata, Chin-Hsuan Wu, Mohammad Mohammadi, Shuhong
Zheng, and Igor Gilitschenski.
\newblock {When Listening Becomes Easier: Scrubbing Visual Cues for
Shortcut-Free VLAs}.
\newblock arXiv preprint arXiv:2610.10912, 2026.
\newblock URL \url{https://arxiv.org/abs/2610.10912}.

\bibitem[Liang et~al.(2026)Liang, Cai, Lai, Zhuang, Lin, Qin, Ye, Liang, and
Xu]{liang2026afro}
Qiwei Liang, Boyang Cai, Minghao Lai, Sitong Zhuang, Tao Lin, Yan Qin, Yixuan
Ye, Jiaming Liang, and Renjing Xu.
\newblock {Bootstrap Dynamic-Aware 3D Visual Representation for Scalable Robot
Learning}.
\newblock In \emph{Proceedings of the IEEE/CVF Conference on Computer Vision
and Pattern Recognition}, pages 13419--13429, 2026.
\newblock URL
\url{https://openaccess.thecvf.com/content/CVPR2026/html/Liang_Bootstrap_Dynamic-Aware_3D_Visual_Representation_for_Scalable_Robot_Learning_CVPR_2026_paper.html}.

\bibitem[Kim et~al.(2026{\natexlab{b}})Kim, Kim, Lee, Lee, Baek, Zhou, Huyen,
Lee, Kang, and Zhang]{kim2026dill}
Junghyun Kim, Ngseo Kim, ChungWoo Lee, Seoyeon Lee, Woo-Jeong Baek, Adam Zhou,
Chip Huyen, Jun-Ki Lee, Gi-Cheon Kang, and Byoung-Tak Zhang.
\newblock {Disentangling Spurious Correlations in Vision-Language-Action Models
via Predicting Domain-Invariant Latent Lookahead}.
\newblock arXiv preprint arXiv:2609.37165, 2026{\natexlab{b}}.
\newblock URL \url{https://arxiv.org/abs/2609.37165}.

\bibitem[Ding et~al.(2025)Ding, Ying, Liu, He, Jiang, Jiang, Torr, and
Bai]{ding2025mosev2}
Henghui Ding, Kaining Ying, Chang Liu, Shuting He, Xudong Jiang, Yu-Gang Jiang,
Philip H.~S. Torr, and Song Bai.
\newblock {MOSEv2: A More Challenging Dataset for Video Object Segmentation in
Complex Scenes}.
\newblock arXiv preprint arXiv:2508.05630, 2025.
\newblock URL \url{https://arxiv.org/abs/2508.05630}.

\bibitem[Chen et~al.(2026{\natexlab{a}})Chen, Shao, Cui, Zhou, Mao, Yang, Wang,
Yang, Chen, and Yue]{chen2026actioncycle}
Guangyan Chen, Qi~Shao, Te~Cui, Zichen Zhou, Weixin Mao, Luojie Yang, Meiling
Wang, Yi~Yang, Hua Chen, and Yufeng Yue.
\newblock {Learning a Unified Latent Action Space from Videos with
Action-centric Cycle Consistency}.
\newblock In \emph{Proceedings of the IEEE/CVF Conference on Computer Vision
and Pattern Recognition}, pages 12871--12880, 2026{\natexlab{a}}.
\newblock URL
\url{https://openaccess.thecvf.com/content/CVPR2026/html/Chen_Learning_a_Unified_Latent_Action_Space_from_Videos_with_Action-centric_CVPR_2026_paper.html}.

\bibitem[Li et~al.(2025)Li, Chen, Deng, Kou, Cao, and
Gu]{li2025multitaskrepresentation}
Qiaobo Li, Zixiang Chen, Yihe Deng, Yiwen Kou, Yuan Cao, and Quanquan Gu.
\newblock {On the Power of Multitask Representation Learning with Gradient
Descent}.
\newblock In \emph{Proceedings of the 28th International Conference on
Artificial Intelligence and Statistics}, volume 258 of \emph{Proceedings of
Machine Learning Research}, pages 4357--4365. PMLR, 2025.
\newblock URL \url{https://proceedings.mlr.press/v258/li25i.html}.

\bibitem[Bi et~al.(2026{\natexlab{b}})Bi, Tan, Xie, Wang, Huang, Liu, Zhao,
Feng, Xiang, Rong, Zhao, Liu, Su, Ma, Su, and Zhu]{bi2026motus}
Hongzhe Bi, Hengkai Tan, Shenghao Xie, Zeyuan Wang, Shuhe Huang, Haitian Liu,
Ruowen Zhao, Yao Feng, Chendong Xiang, Yinze Rong, Hongyan Zhao, Hanyu Liu,
Zhizhong Su, Lei Ma, Hang Su, and Jun Zhu.
\newblock {Motus: A Unified Latent Action World Model}.
\newblock In \emph{Proceedings of the IEEE/CVF Conference on Computer Vision
and Pattern Recognition}, pages 35101--35113, 2026{\natexlab{b}}.
\newblock URL
\url{https://openaccess.thecvf.com/content/CVPR2026/html/Bi_Motus_A_Unified_Latent_Action_World_Model_CVPR_2026_paper.html}.

\bibitem[Li et~al.(2026)Li, Zhang, Luo, Yang, Wang, Zhang, Yu, Gao, Xue, Zhou,
Zhu, Ding, Shen, and Xu]{li2026causalworldmodelingrobot}
Lin Li, Qihang Zhang, Yiming Luo, Shuai Yang, Ruilin Wang, Luyao Zhang, Mingrui
Yu, Zelin Gao, Nan Xue, Boyu Zhou, Xing Zhu, Mingyu Ding, Yujun Shen, and
Yinghao Xu.
\newblock {Causal World Modeling for Robot Control}.
\newblock In \emph{Proceedings of Robotics: Science and Systems}, Sydney,
Australia, July 2026.
\newblock \doi{10.15607/RSS.2026.XXII.016}.
\newblock URL \url{https://www.roboticsproceedings.org/rss22/p016.html}.

\bibitem[Liu et~al.(2026)Liu, Feng, Kong, Lu, Tang, Zhang, Murphy, Finn, and
Du]{liu2026wav}
Yuejiang Liu, Fan Feng, Lingjing Kong, Weifeng Lu, Jinzhou Tang, Kun Zhang,
Kevin Murphy, Chelsea Finn, and Yilun Du.
\newblock {World Action Verifier: Self-Improving World Models via
Forward-Inverse Asymmetry}.
\newblock arXiv preprint arXiv:2604.01985, 2026.
\newblock URL \url{https://arxiv.org/abs/2604.01985}.

\bibitem[Seo et~al.(2026)Seo, Kim, and Kwak]{seo2026acid}
Gawon Seo, Dongwon Kim, and Suha Kwak.
\newblock {ACID: Action Consistency via Inverse Dynamics for Planning with
World Models}.
\newblock arXiv preprint arXiv:2607.02403, 2026.
\newblock URL \url{https://arxiv.org/abs/2607.02403}.

\bibitem[Chen et~al.(2026{\natexlab{b}})Chen, Chen, Chen, Cai, Liu, Li, Liang,
Lin, Ge, Gu, Deng, Guo, Nian, Xie, Chen, Su, Xu, Liu, Hu, Gao, Wang, Liang,
Qin, Yang, Luo, and Mu]{chen2026robotwin2}
Tianxing Chen, Zanxin Chen, Baijun Chen, Zijian Cai, Yibin Liu, Zixuan Li,
Qiwei Liang, Xianliang Lin, Yiheng Ge, Zhenyu Gu, Weiliang Deng, Yubin Guo,
Tian Nian, Xuanbing Xie, Qiangyu Chen, Kailun Su, Tianling Xu, Guodong Liu,
Mengkang Hu, Huan-Ang Gao, Kaixuan Wang, Zhixuan Liang, Yusen Qin, Xiaokang
Yang, Ping Luo, and Yao Mu.
\newblock {RoboTwin 2.0: A Scalable Data Generator and Benchmark with Strong
Domain Randomization for Robust Bimanual Robotic Manipulation}.
\newblock In \emph{Proceedings of the 43rd International Conference on Machine
Learning}, volume 306 of \emph{Proceedings of Machine Learning Research},
pages 13673--13699. PMLR, 2026{\natexlab{b}}.
\newblock URL \url{https://proceedings.mlr.press/v306/chen26j.html}.

\bibitem[Fei et~al.(2026)Fei, Wang, Shi, Dai, Cai, Qian, Ji, He, Zhang, Fei,
Fu, Gong, and Qiu]{fei2026liberoplus}
Senyu Fei, Siyin Wang, Junhao Shi, Zihao Dai, Jikun Cai, Pengfang Qian, Li~Ji,
Xinzhe He, Shiduo Zhang, Zhaoye Fei, Jinlan Fu, Jingjing Gong, and Xipeng
Qiu.
\newblock {LIBERO-Plus: A Progressive Robustness Benchmark for
Visual-Language-Action Models}.
\newblock In \emph{Proceedings of the IEEE/CVF Conference on Computer Vision
and Pattern Recognition}, pages 38574--38583, 2026.
\newblock URL
\url{https://openaccess.thecvf.com/content/CVPR2026/html/Fei_LIBERO-Plus_A_Progressive_Robustness_Benchmark_for_Visual-Language-Action_Models_CVPR_2026_paper.html}.

\bibitem[{NVIDIA} et~al.(2025){NVIDIA}, Bjorck, Casta{\~n}eda, Cherniadev, Da,
Ding, Fan, Fang, Fox, Hu, Huang, Jang, Jiang, Kautz, Kundalia, Lao, Li, Lin,
Lin, Liu, Llontop, Magne, Mandlekar, Narayan, Nasiriany, Reed, Tan, Wang,
Wang, Wang, Wang, Xiang, Xie, Xu, Xu, Ye, Yu, Zhang, Zhang, Zhao, Zheng, and
Zhu]{nvidia2025gr00tn1openfoundation}
{NVIDIA}, Johan Bjorck, Fernando Casta{\~n}eda, Nikita Cherniadev, Xingye Da,
Runyu Ding, Linxi~"Jim" Fan, Yu~Fang, Dieter Fox, Fengyuan Hu, Spencer Huang,
Joel Jang, Zhenyu Jiang, Jan Kautz, Kaushil Kundalia, Lawrence Lao, Zhiqi Li,
Zongyu Lin, Kevin Lin, Guilin Liu, Edith Llontop, Loic Magne, Ajay Mandlekar,
Avnish Narayan, Soroush Nasiriany, Scott Reed, You~Liang Tan, Guanzhi Wang,
Zu~Wang, Jing Wang, Qi~Wang, Jiannan Xiang, Yuqi Xie, Yinzhen Xu, Zhenjia Xu,
Seonghyeon Ye, Zhiding Yu, Ao~Zhang, Hao Zhang, Yizhou Zhao, Ruijie Zheng,
and Yuke Zhu.
\newblock {GR00T N1: An Open Foundation Model for Generalist Humanoid Robots}.
\newblock arXiv preprint arXiv:2503.14734, 2025.
\newblock URL \url{https://arxiv.org/abs/2503.14734}.

\bibitem[Liu et~al.(2023)Liu, Zhu, Gao, Feng, Liu, Zhu, and
Stone]{liu2023libero}
Bo~Liu, Yifeng Zhu, Chongkai Gao, Yihao Feng, Qiang Liu, Yuke Zhu, and Peter
Stone.
\newblock {LIBERO: Benchmarking Knowledge Transfer for Lifelong Robot
Learning}.
\newblock In \emph{Advances in Neural Information Processing Systems},
volume~36, pages 44776--44791. Curran Associates, Inc., 2023.
\newblock \doi{10.52202/075280-1939}.
\newblock URL
\url{https://proceedings.neurips.cc/paper_files/paper/2023/hash/8c3c666820ea055a77726d66fc7d447f-Abstract-Datasets_and_Benchmarks.html}.

\bibitem[Black et~al.(2025)Black, Brown, Darpinian, Dhabalia, Driess, Esmail,
Equi, Finn, Fusai, Galliker, Ghosh, Groom, Hausman, Ichter, Jakubczak, Jones,
Ke, LeBlanc, Levine, Li-Bell, Mothukuri, Nair, Pertsch, Ren, Shi, Smith,
Springenberg, Stachowicz, Tanner, Vuong, Walke, Walling, Wang, Yu, and
Zhilinsky]{black2025pi05}
Kevin Black, Noah Brown, James Darpinian, Karan Dhabalia, Danny Driess, Adnan
Esmail, Michael~Robert Equi, Chelsea Finn, Niccolo Fusai, Manuel~Y. Galliker,
Dibya Ghosh, Lachy Groom, Karol Hausman, Brian Ichter, Szymon Jakubczak, Tim
Jones, Liyiming Ke, Devin LeBlanc, Sergey Levine, Adrian Li-Bell, Mohith
Mothukuri, Suraj Nair, Karl Pertsch, Allen~Z. Ren, Lucy~Xiaoyang Shi, Laura
Smith, Jost~Tobias Springenberg, Kyle Stachowicz, James Tanner, Quan Vuong,
Homer Walke, Anna Walling, Haohuan Wang, Lili Yu, and Ury Zhilinsky.
\newblock {$\pi_{0.5}$}: A vision-language-action model with open-world
generalization.
\newblock In \emph{Proceedings of the 9th Conference on Robot Learning}, volume
305 of \emph{Proceedings of Machine Learning Research}, pages 17--40. PMLR,
2025.
\newblock URL \url{https://proceedings.mlr.press/v305/black25a.html}.

\end{thebibliography}
\end{document}